\documentclass[10pt,twocolumn,letterpaper]{article}
\usepackage[pagenumbers]{cvpr}
\usepackage{graphicx}
\usepackage{amsmath}
\usepackage{amssymb}
\usepackage{booktabs}
\usepackage{colortbl}
\usepackage{tabularx}
\newcolumntype{C}{>{\centering\arraybackslash}X}
\definecolor{oursrow}{gray}{0.92}
\newcommand{\ours}{\rowcolor{oursrow}}
\newcommand{\second}[1]{\underline{#1}}
\newcommand{\cm}{\checkmark}
\newcommand{\xm}{$\times$}
\usepackage{multirow}
\usepackage{xspace}
\usepackage{bm}
\usepackage{tikz}
\usetikzlibrary{arrows.meta,positioning,fit,calc}
\usepackage{caption}
\usepackage{microtype}

\newcommand{\method}{AARI\xspace}
\newcommand{\nuplan}{nuPlan\xspace}
\newcommand{\carla}{CARLA\xspace}
\newcommand{\mtr}{MTR\xspace}
\newcommand{\Arep}{A^{\mathrm{rep}}}
\newcommand{\Brep}{B^{\mathrm{rep}}}

\usepackage{enumitem}
\makeatletter
\renewcommand\paragraph{\@startsection{paragraph}{4}{\z@}{0.5ex \@plus 0.2ex \@minus 0.1ex}{-1em}{\normalfont\normalsize\bfseries}}
\makeatother

\definecolor{cvprblue}{rgb}{0.21,0.49,0.74}
\usepackage[pagebackref,breaklinks,colorlinks,allcolors=cvprblue]{hyperref}

\def\confName{}
\def\confYear{}

\title{What Does My Plan Change?\\Learning Plan-Conditioned Agent Responses from Matched Interventions}

\author{Changjie Liu$^{1}$\quad Zhuolin Liu$^{1}$\quad Haobo Zhang$^{1}$\quad Nan Li$^{1,*}$\quad Hong Chen$^{2}$\\[0.6ex]
$^{1}$College of Automotive and Energy Engineering, Tongji University, Shanghai 201804, China\\
$^{2}$College of Electronic and Information Engineering, Tongji University, Shanghai 201804, China\\[0.4ex]
{\tt\small \{2532925, 2154182, 2250421, li\_nan\}@tongji.edu.cn,\ chenhong2019@tongji.edu.cn}}

\begin{document}
\maketitle
{\renewcommand{\thefootnote}{$*$}\footnotetext{Corresponding author: Nan Li.}}
\begin{abstract}
Interactive planners query motion predictors with candidate ego plans, yet these predictors are trained on driving logs in which each state is observed under a single ego plan.
We show in simulation that, at a fixed training budget, such supervision leaves a plan-conditioned forecaster nearly blind to the plan.
On held-out \carla scenes, a pretrained forecaster with a plan pathway recovers at most 14\% of the agents' response to an alternative plan, even when it is trained on the futures realized under both plans with the same budget as our model.
We obtain the missing supervision through matched interventions, which execute two plans from the same simulator state.
Each plan is executed twice so that spontaneous switches in the simulated traffic are not mistaken for responses.
On these pairs, we train Action--Agent Relational Injection (\method), a small module through which a frozen Motion Transformer (\mtr) attends to the ego plan. We supervise the difference between the two forecasts both in the predicted distribution and in each candidate trajectory.
Compared with a control trained on the same executions and budget but without the paired losses, \method reduces the response error by 42--56\% in unseen towns and recovers 43--58\% of the response.
Single-plan rollouts with random plans and 2.5 times as many executions recover 35\%, and a rule based on the Intelligent Driver Model (IDM) recovers 33\%.
The benefit carries over to unseen plans and to matched interventions on \nuplan logs with IDM agents.
\end{abstract}

\section{Introduction}
\label{sec:intro}

\begin{figure}[t]
\centering
\includegraphics[width=\columnwidth]{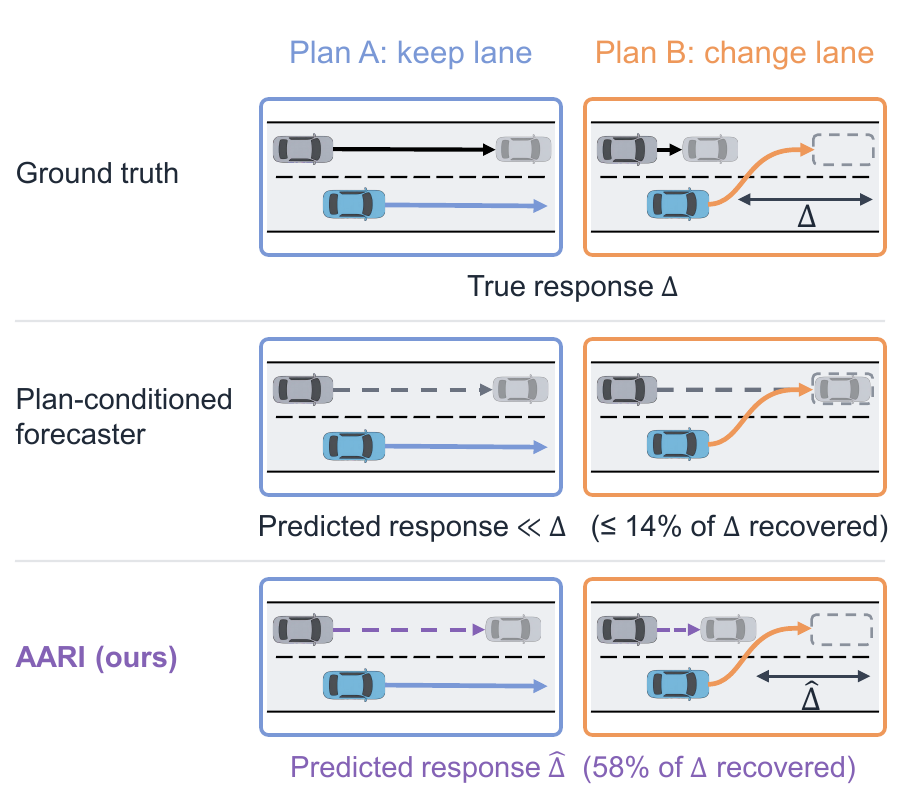}
\caption{\textbf{Response to a plan change.} In the ground truth, the vehicle behind brakes when the ego vehicle changes lanes. A plan-conditioned forecaster trained only on realized futures predicts nearly the same future under both plans, whereas \method predicts the response. Solid lines show executed trajectories, dashed lines show predictions, and the percentages give the share of the true response $\Delta$ that each model recovers on test set 2 (\cref{tab:main,tab:closed}).}
\label{fig:teaser}
\end{figure}

\begin{figure*}[t]
\centering
\includegraphics[width=\textwidth]{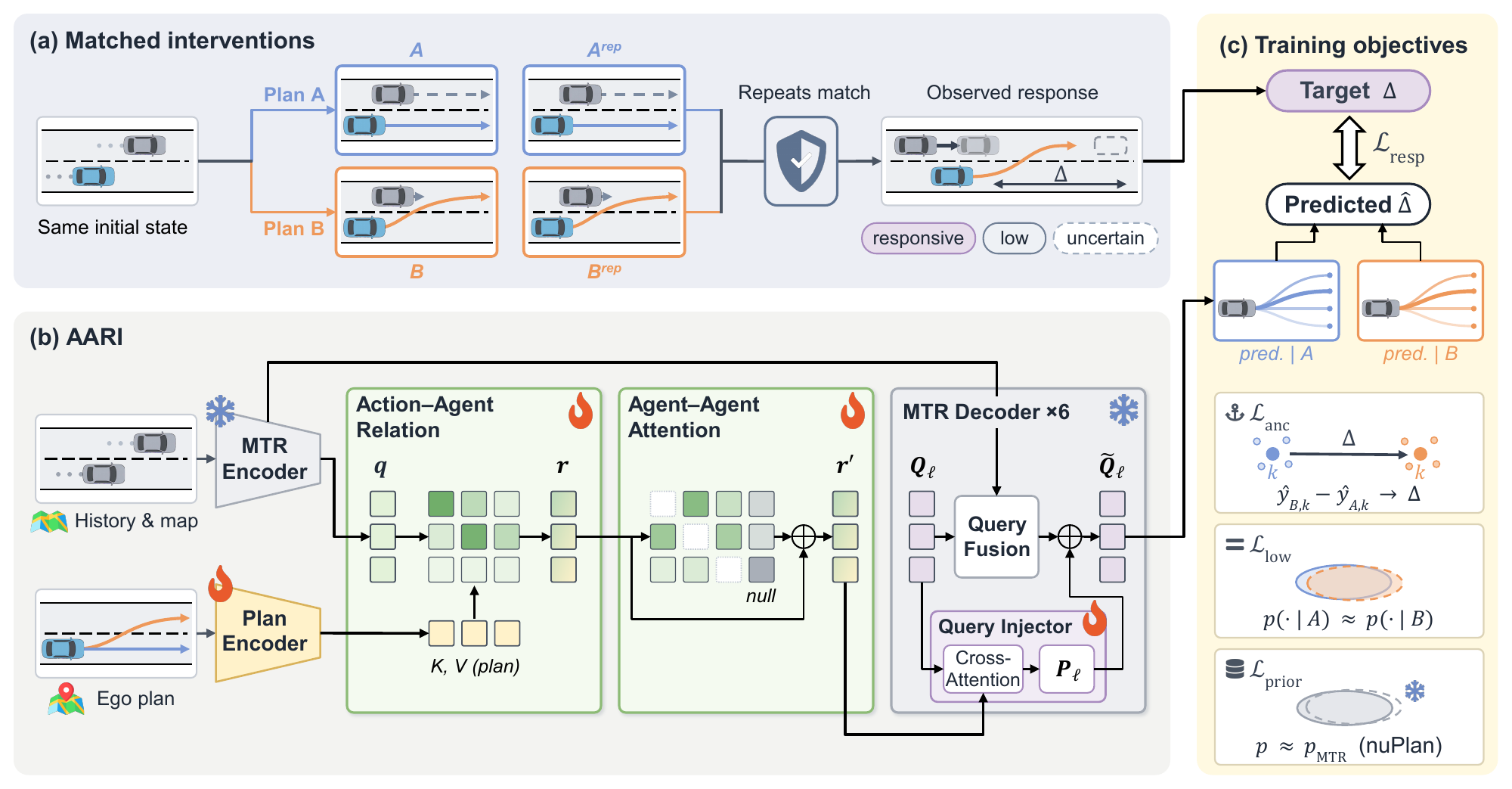}
\caption{\textbf{Overview.} (a) One state is executed twice under each of two ego plans. A group is kept only if both repeats match, and each agent's response $\Delta$ is labeled against the variation between repeats. (b) \method relates every agent to the plan through action--agent and agent--agent attention and injects these relations into the motion queries of each decoder layer of a frozen \mtr, with the same weights under both plans. (c) The response is supervised in the distribution ($\mathcal L_{\mathrm{resp}}$) and in the candidates that explain the realized future ($\mathcal L_{\mathrm{anc}}$), while $\mathcal L_{\mathrm{low}}$ and $\mathcal L_{\mathrm{prior}}$ keep the forecasts for low-response agents and real logs unchanged. Flames and snowflakes mark trained and frozen modules.}
\label{fig:method}
\end{figure*}

Interactive planners evaluate candidate ego plans by predicting how surrounding traffic will react to each of them~\cite{huang2023dipp,huang2023gameformer,huang2023dtpp}.
Before merging, for instance, a planner should know whether the vehicle behind will brake or keep its speed.
Action-conditioned driving world models pursue the same question in pixel space~\cite{hu2023gaia1,gao2024vista}.
A plan-conditioned forecaster answers it at the level of agent trajectories, where the response can be measured directly.
What a planner needs is the change in the forecast between two candidate plans.

Learning this difference from driving logs is difficult.
Each log records a single executed ego trajectory together with the future it produced~\cite{ettinger2021womd,caesar2021nuplan}, so a plan-conditioned predictor never observes the same situation under two plans.
The logged plan is also largely predictable from the scene, so a predictor can fit the logs while ignoring the plan, a shortcut also known from imitation learning~\cite{dehaan2019causal}.
We find that the problem persists even when the training data contain the same state executed under two plans: at equal budget, predictors trained only on the realized futures stay nearly blind to the plan (\cref{sec:claim1}).
Randomizing the plan in single-plan rollouts helps, but a model trained on 2.5 times as many executions still recovers 35\% of the response, compared with 58\% with paired supervision.

We obtain the missing supervision through \emph{matched interventions}.
In \carla~\cite{dosovitskiy2017carla}, we execute two different ego plans from the same initial state and use the resulting change in each agent's future as the training target (\cref{fig:teaser}).
Simulated traffic, however, is not exactly repeatable.
Executing the same plan twice usually reproduces the future, but occasionally an agent switches to one of a few alternative futures (\cref{sec:repeat}), and with a single pair of executions such a switch would be mistaken for a response.
We therefore execute every plan twice, keep a group only if both repetitions agree, and label an agent as responsive only if its change between plans clearly exceeds its variation between repetitions.

To learn from these pairs, we propose Action--Agent Relational Injection (\method), a plan pathway with 0.52M parameters on top of a frozen, pretrained Motion Transformer (\mtr)~\cite{shi2022mtr}.
Each agent attends to the plan expressed in its own frame, an agent--agent attention step propagates these plan relations between agents, and the result is injected into the motion queries of all six decoder layers.
We supervise the response with three losses.
The first matches the difference between the predicted means to the observed response.
Because this can be satisfied by reweighting a fixed set of candidates, a second loss moves the candidates closest to the realized future by the observed response; the displacement of a candidate is well defined because \mtr decodes it from the same intention query under both plans.
A third loss keeps the forecasts of low-response agents unchanged.

In four unseen \carla towns, paired supervision reduces the response error by 42\% and 56\% on the two test sets relative to a control trained on the same executions and budget without the paired losses.
With the candidate-level loss, the predicted response is carried by displaced trajectories, and the model generalizes to plan changes not seen during training.
On \nuplan logs with agents driven by the Intelligent Driver Model (IDM)~\cite{treiber2000idm}, the same training on matched interventions reduces the response error of its control by 18\%.
Our contributions are as follows.
\begin{itemize}[leftmargin=*,itemsep=1pt,topsep=2pt]
  \item We propose a matched-intervention protocol that executes both plans twice and labels responses relative to the variation between repetitions. We also show that \carla traffic switches between discrete futures even when unperturbed.
  \item We introduce distribution- and candidate-level paired losses that make a frozen multimodal predictor respond to the ego plan in its trajectories as well as in its mixture weights, together with \method, a relational pathway that carries the plan into every decoder layer.
  \item We show with equal-budget controls in \carla and on \nuplan logs that supervising the matched difference accounts for the gain at equal executions and updates.
\end{itemize}

\section{Related Work}
\label{sec:related}

\paragraph{Motion forecasting and plan conditioning.}
Transformer forecasters~\cite{ngiam2022scenetransformer,nayakanti2023wayformer,zhou2023qcnet,shi2022mtr,shi2024mtrpp} and interaction-aware variants~\cite{sun2022m2i} predict multimodal futures, jointly or autoregressively~\cite{seff2023motionlm}, and are trained and scored on logged futures~\cite{ettinger2021womd} with best-of-$k$ metrics.
Several forecasters condition on the ego vehicle: PRECOG on its goal~\cite{rhinehart2019precog}, ScePT on its motion for what-if analysis~\cite{chen2022scept}, and PiP and conditional behavior prediction (CBP) on its planned trajectory~\cite{song2020pip,tolstaya2021cbp}.
Planners query or co-optimize such predictors with candidate plans~\cite{huang2023dipp,huang2023gameformer,yu2025hype,chen2023ijp,huang2023dtpp}.
All of these models learn the conditional mapping from logs in which each scene shows one plan, a setting in which imitation learners are known to exploit ego shortcuts~\cite{dehaan2019causal,wen2020copycat,cheng2024plantf,li2024egostatus}.
They are evaluated against logged futures or qualitatively, and Tang \etal~\cite{tang2022interventional} note that such queries need not match how others would react to an executed plan.
BranchDrive executes a bank of ego interventions from one history, with verified replay fidelity, to predict the ego vehicle's own outcome~\cite{khanzada2026branchdrive}. We instead predict the response of the other agents, and we repeat every branch because game-engine simulators, including \carla, are not bitwise repeatable~\cite{chance2022determinism}.

\paragraph{Reactive simulation.}
Learned traffic simulators generate reactive agents~\cite{suo2021trafficsim,zhong2023ctg,huang2024vbd,wu2024smart,zhang2025catk,rowe2024ctrlsim,gulino2023waymax,wang2026behaviorworldgen} and are scored against logged behavior~\cite{montali2023wosac}, and InterSim simulates responses to an updated ego plan~\cite{sun2022intersim}.
ReactSim-Bench~\cite{zhang2026reactsim} scores such agents, including \mtr re-run in closed loop, by collisions, map compliance, and kinematics when the ego vehicle deviates from the log. These measures, like those of causal-agent benchmarks for world models~\cite{schofield2025beyond}, assess plausibility. Our evaluation instead measures agreement with the response that actually occurs. Which agents are simulated also matters for planning, since learned agents change planner rankings relative to \nuplan's IDM agents~\cite{hagedorn2025reactive,peng2025nuplanr}.

\paragraph{Action-conditioned world models.}
Driving world models condition generation on ego actions~\cite{hu2023gaia1,gao2024vista,zhang2024copilot4d} and compare candidate plans~\cite{wang2024drivewm}, following earlier latent world models~\cite{ha2018worldmodels,hafner2023dreamerv3,liu2026lwmsurvey}.
Such models can fit their data while ignoring the action~\cite{cai2026whatif}. Proposed remedies enforce counterfactual consistency~\cite{shi2026coco}, post-train on counterfactuals~\cite{li2026dreamtrue}, align predicted and observed intervention effects~\cite{chen2026worldsync}, keep only action contrasts~\cite{chen2026cqm}, or use simulated or replayed counterfactual scenes~\cite{rahimi2023simtoreal,zhang2026counterfactual,roelofs2022causalagents}.
Concurrently, Balestriero \etal prove that a world model trained on factual transitions cannot identify individual counterfactuals, and recover them for smooth physical systems by reusing the observed residual when actions and hidden disturbances act through separate channels~\cite{balestriero2026cwm}. In traffic, the response of the other agents to the ego action is itself the effect to be predicted.
We study this failure in multi-agent forecasting, where one must also decide which agents change, and where the counterfactual outcome has to be measured before it can serve as supervision.
With both outcomes observed, the paired loss regresses the observed effect, as in treatment-effect estimation~\cite{shalit2017tarnet,kunzel2019metalearners}.

\section{Matched Interventions}
\label{sec:problem}
\label{sec:data}

\subsection{Plan-conditioned response}
Let $H$ be the observed histories of the ego vehicle and $N$ surrounding agents, and $M$ the road map.
A candidate ego plan $A$ fixes the ego vehicle's intended poses and velocities over the 8\,s horizon.
A plan-conditioned predictor models the distribution $p(y^i\mid H,M,A)$ of the future trajectory $y^i$ of each agent $i$.
We ask how each agent's future changes between two plans $A$ and $B$ applied to the same state.
Logged data cannot answer this question, because each logged state is observed under a single plan.

Executing $A$ and $B$ from the same state under the same exogenous conditions yields, for agent $i$, the futures $y^i_A(t)$ and $y^i_B(t)$ realized under each plan, which we call factual futures.
The observed response is
\begin{equation}
  \Delta^i(t)=y^i_B(t)-y^i_A(t).
  \label{eq:response}
\end{equation}
The predicted response compares the means of the two predicted distributions.
Let $\mu^i_b(t)=\sum_k\pi^i_{b,k}\hat y^i_{b,k}(t)$ be the probability-weighted mean of the 64 candidates under plan $b\in\{A,B\}$, taken before non-maximum suppression (NMS). The predicted response is
\begin{equation}
  \hat\Delta^i(t)=\mu^i_B(t)-\mu^i_A(t).
  \label{eq:pred_response}
\end{equation}
A planner that rolls out one forecast per agent uses the most likely mode instead, so we also evaluate the response of the most likely mode, $\hat\Delta^i_{\mathrm{top}}=\hat y^i_{B,\mathrm{top}}-\hat y^i_{A,\mathrm{top}}$.
Coverage, the share of agents with a mode within 2\,m of the realized plan-$B$ endpoint, measures whether the distribution under $B$ contains the realized future.

\subsection{Executing matched branches}
Each group starts from a scene with an ego vehicle and four surrounding agents driven by the \carla Traffic Manager.
The simulator runs synchronously, and we record 1.1\,s of shared history and an 8\,s future at 10\,Hz.
Plan $A$ keeps the lane, and plan $B$ changes to the right lane or lowers the target speed by 4\,m/s (following) or 2\,m/s (intersection).
A tracking controller drives the ego vehicle along each plan.
Every group executes four branches from the same simulator state: $A$, a repeat $\Arep$, $B$, and a repeat $\Brep$.
A group is kept only if \emph{both} repeat pairs reproduce within 0.1\,m and 0.1\,m/s at every frame and within 0.03\,m at the 95th percentile, which we call the repeat gate. Further criteria are listed in Appendix~A.

\subsection{Repeatability of simulated traffic}
\label{sec:repeat}
\begin{figure}[t]
  \centering
  \includegraphics[width=\columnwidth]{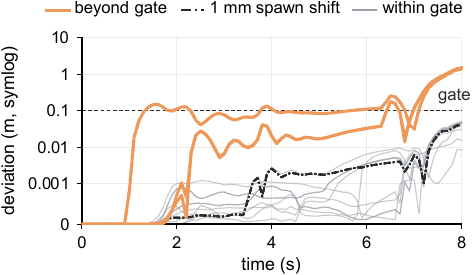}
  \caption{\textbf{Discrete future switching.} Deviation of one agent from its most frequent future in 60 executions of plan $A$ from the same state. Three executions leave the gate, two of which nearly coincide, and ten stay within it; the remaining 47 are bit-identical and omitted. Dash-dotted lines show executions after a 1\,mm shift of the ego spawn position. The gate compares the two executions of a pair with each other, so a pair can fail even when both stay within 0.1\,m of the most frequent future.}
  \label{fig:repeat}
\end{figure}

We executed one scene 30 times with all four branches.
$A$ and $\Arep$ differed in 11 repetitions and failed the repeat gate in 6, while $B$ and $\Brep$ were bit-identical in all 30.
Of the 60 executions of plan $A$, 47 were bit-identical, ten deviated by millimeters, and three jumped to an alternative future beyond the gate. The same alternatives recurred with identical values across simulator restarts (\cref{fig:repeat}).
The first difference appeared in one agent 1.0--2.0\,s into the future, while the ego vehicle was about 14\,m away.
The outcome was also sensitive to the initial state, and shifting the ego spawn position by 0.1, 1, or 10\,mm changed it in all 30 trials (ten per shift).

The behavior is not specific to this scene. Among 14 other groups, replayed 70 times in total, 12 showed differing repeats, and 6 replays failed the gate.
Repeating $A$ alone is not enough, because $B$ can switch while $A$ does not.
During collection, 29 groups passed the repeat gate on $A$ but were rejected because $B$ failed to reproduce.
Even in the admitted test groups, 26--33\% of responsive agents switch at least once in ten perturbed executions of one plan, and we use these executions to test the labels in \cref{sec:claim2}.

\subsection{Labels and data}
We label each agent by comparing its change between plans with its variation between repetitions.
Let $s^i_p$ and $s^i_v$ be the root-mean-square (RMS) over time of the position and velocity differences between two executions of $A$, and $d^i_p$, $d^i_v$ the corresponding RMS differences between $A$ and $B$.
Agent $i$ is \emph{responsive} if $d^i_p>\max(0.1\,\mathrm{m},5s^i_p)$ or $d^i_v>\max(0.1\,\mathrm{m/s},5s^i_v)$; it is \emph{low-response} if instead both $d^i_p\le\max(0.02\,\mathrm{m},2s^i_p)$ and $d^i_v\le\max(0.02\,\mathrm{m/s},2s^i_v)$; otherwise it is \emph{uncertain}.

The data cover lane-change, following, and intersection interactions.
Training uses Town10HD, Town01, and Town04, with one in five layout clusters held out for validation.
Two test sets come from four other towns.
Test set 1 (Town03 and Town05) has 84 groups with 131 responsive agents, and test set 2 (Town06 and Town07) has 68 groups with 159.
The training and validation sets contain 393 and 65 groups.
Code, protocol, and data will be released.

\section{Action--Agent Relational Injection}
\label{sec:method}

\method adds a plan pathway to a frozen, pretrained multimodal predictor.
A plan encoder tokenizes the ego plan, each agent attends to these tokens and to the other agents, and the resulting relation features are injected into every decoder layer, so that both the candidate trajectories and their probabilities depend on the plan (\cref{fig:method}).

\subsection{Architecture}
\paragraph{Frozen motion prior.}
We use the \mtr~\cite{shi2022mtr} checkpoint released with ReactSim-Bench~\cite{zhang2026reactsim}, which keeps the original architecture and is trained on \nuplan~\cite{caesar2021nuplan}.
It encodes target-centric agent histories and map polylines and decodes 64 motion queries through six decoder layers.
Prediction heads output Gaussian mixture trajectories and scores, from which NMS selects six modes.
All \mtr parameters and normalization statistics stay frozen.

\paragraph{Plan tokens.}
The 8\,s plan is resampled every 0.5\,s into 16 tokens.
For each target agent, token positions are expressed in the agent's local frame, headings are expressed relative to the agent's heading, velocities are rotated into its frame, and a validity mask marks missing samples.
The plan encoder embeds each token $m$ with its timestamp using a multilayer perceptron (MLP), $\mathbf e_m=\mathrm{MLP}([x_m,y_m,\sin\psi_m,\cos\psi_m,v^x_m,v^y_m,t_m])$.

\paragraph{Action--agent relations.}
For each agent $i$, a query $\mathbf q_i$ is formed from its encoder feature, its last observed state, and a pooled map feature.
The agent attends over the plan tokens,
\begin{equation}
  \mathbf r_i=\sum_{m=1}^{16}\alpha_{im}\,W_V\mathbf e_m,\qquad
  \alpha_{im}=\frac{\exp(o_{im})}{\sum_{m'}\exp(o_{im'})},
  \label{eq:relation}
\end{equation}
with logits $o_{im}=\mathbf q_i^\top W_K\mathbf e_m/\sqrt D$, feature dimension $D$, and learned projections $W_K,W_V$.
An agent--agent attention step then lets each agent read the plan relations of the others, $\mathbf r'_i=\mathbf r_i+\sum_{i'\neq i}\beta_{ii'}W'_V\mathbf r_{i'}$, with an additional null slot of zero logit and value, so an agent can ignore all others.

\paragraph{Query injection.}
Let $Q_\ell$ be the motion-query features after the query-fusion block of decoder layer $\ell$.
A per-layer query injector attends from the queries to the relation features of the scene's agents and adds a residual,
\begin{equation}
  \widetilde Q_\ell=Q_\ell+P_\ell\big(\mathrm{Attn}(Q_\ell,\{\mathbf r'_i\})\big),\qquad \ell=1,\dots,6,
  \label{eq:inject}
\end{equation}
where $P_\ell$ is a linear projection initialized to zero and the residual is disabled when the plan has no valid token.
The modified queries pass through the frozen heads, so the plan moves both the 64 candidate trajectories and their scores before NMS.
At initialization the model reproduces \mtr's outputs exactly, and the pathway adds 0.52M trainable parameters to the 65.8M frozen ones.

\subsection{Training objectives}
For a training group with branches $A$ and $B$ and one \nuplan sample $z$, the objective is
\begin{equation}
\begin{aligned}
  \mathcal L={}&\tfrac12\mathcal L_{\mathrm{fact}}(A)+\tfrac12\mathcal L_{\mathrm{fact}}(B)+\mathcal L_{\mathrm{fact}}(z)\\
  &+\lambda_{\mathrm{resp}}\mathcal L_{\mathrm{resp}}+\lambda_{\mathrm{anc}}\mathcal L_{\mathrm{anc}}\\
  &+\lambda_{\mathrm{low}}\mathcal L_{\mathrm{low}}+\lambda_{\mathrm{prior}}\mathcal L_{\mathrm{prior}}(z).
\end{aligned}
\label{eq:loss}
\end{equation}

\paragraph{Factual terms.}
$\mathcal L_{\mathrm{fact}}$ is \mtr's original training loss, applied to each \carla branch conditioned on its own plan and to \nuplan samples conditioned on the logged ego future.

\paragraph{Paired response.}
$\mathcal L_{\mathrm{resp}}$ supervises the change between plans directly,
\begin{equation}
  \mathcal L_{\mathrm{resp}}=\frac{1}{|\mathcal I|}\sum_{i\in\mathcal I}\frac{1}{|\mathcal T_i|}\sum_{t\in\mathcal T_i}\rho\big(\hat\Delta^i(t)-\Delta^i(t)\big),
  \label{eq:resp}
\end{equation}
where $\hat\Delta$ is the predicted response of \cref{eq:pred_response}, $\rho$ is the smooth-$\ell_1$ loss summed over coordinates, and $\mathcal I$ contains all agents valid in both branches.
Because $\hat\Delta$ is built from probability-weighted means of the full candidate set, the loss can be reduced by moving candidates or by reweighting them.
In practice, a model trained with $\mathcal L_{\mathrm{resp}}$ alone responds only by reweighting (\cref{sec:claim3}).

\paragraph{Candidate-level response.}
\mtr's 64 candidates come from 64 fixed intention queries, so candidate $k$ under plan $A$ and candidate $k$ under plan $B$ are produced by the same query, and their displacement $\hat y_{B,k}-\hat y_{A,k}$ is well defined.
We require the candidates closest to the realized future, weighted by their probability, to move by the realized response.
With responsibilities $w^i_{b,k}\propto\pi^i_{b,k}\exp(-(\epsilon^i_{b,k})^2/2\sigma^2)$, where $\epsilon^i_{b,k}$ is the time-averaged distance of candidate $k$ to the executed trajectory $y^i_b$, $\sigma=2$\,m, and $\bar w^i_k=(w^i_{A,k}+w^i_{B,k})/2$, the candidate-level loss is
\begin{equation}
  \mathcal L_{\mathrm{anc}}=\sum_k\bar w^i_k\,\operatorname*{mean}_{t\in\mathcal T_i}\rho\big(\hat y^i_{B,k}(t)-\hat y^i_{A,k}(t)-\Delta^i(t)\big),
  \label{eq:anc}
\end{equation}
averaged over the agents of \cref{eq:resp}.
The responsibilities are normalized over $k$ and receive no gradient.
For a low-response agent, $\Delta\approx0$, so these candidates stay in place.

\paragraph{Low response.}
For agents labeled low-response, $\mathcal L_{\mathrm{low}}$ penalizes the squared maximum mean discrepancy (MMD) between the two weighted candidate sets, using a Gaussian trajectory kernel with a bandwidth of 1\,m, symmetrized by stopping the gradient on each set in turn.

\paragraph{Prior preservation.}
$\mathcal L_{\mathrm{prior}}$ is the same MMD between the model's prediction on \nuplan and that of the frozen \mtr with the pathway disabled, which keeps the behavior on real logs close to that of \mtr.
We do not apply it to the \carla branches, where it would pull the prediction under plan $B$ toward the plan-blind forecast.

\paragraph{Weights.}
Each coefficient is set so that, at the start of paired training, the median gradient norm of its term over the training pairs is one tenth of that of $\mathcal L_{\mathrm{fact}}$.

\section{Experiments}
\label{sec:experiments}

\begin{table*}[t]
\centering
\caption{\textbf{Response prediction} on \carla and factual accuracy (minADE$_6$ of moving agents) on \nuplan. Top is the skill of the most likely mode, and Cov.\ is the share of agents with a mode within 2\,m of the plan-$B$ endpoint. RE, LFC, and minADE$_6$ are in meters; Skill, Top, and Cov.\ are in percent. Bold and underlining mark the best and second-best results except for \mtr; LFC and minADE$_6$ are not ranked, and a dash marks a metric that does not apply.}
\label{tab:main}
\setlength{\tabcolsep}{1.7pt}
\begin{tabularx}{\textwidth}{l C CCCCCC C c}
\toprule
& & \multicolumn{6}{c}{\carla test set 2} & Test set 1 & \nuplan \\
\cmidrule(lr){3-8}\cmidrule(lr){9-9}\cmidrule(lr){10-10}
Model & Paired & RE\,$\downarrow$ & Skill\,$\uparrow$ & Top\,$\uparrow$ & AUROC\,$\uparrow$ & LFC\,$\downarrow$ & Cov.\,$\uparrow$ & Skill\,$\uparrow$ & minADE$_6$\,$\downarrow$ \\
\midrule
\mtr~\cite{shi2022mtr} & -- & 2.622 & 0.0 & 0.0 & 0.500 & 0.000 & 37.1 & 0.0 & 0.793 \\
IDM~\cite{treiber2000idm} & -- & 1.760 & 32.8 & \second{32.8} & 0.688 & 0.070 & -- & 20.9 & -- \\
\midrule
Pooled (CBP-style~\cite{tolstaya2021cbp}) & \xm & 2.548 & 2.8 & $-$2.7 & 0.619 & 0.137 & 35.2 & 2.9 & 0.776 \\
Pooled-mean w/o paired & \xm & 2.427 & 7.4 & 2.8 & 0.747 & 0.124 & 50.3 & 6.5 & 0.815 \\
Pooled-mean & \cm & 1.351 & 48.5 & $-$12.2 & \second{0.931} & 0.132 & 43.8 & 36.8 & 0.821 \\
\midrule
Relational & \xm & 2.606 & 0.6 & $-$0.1 & 0.491 & 0.089 & 37.1 & 0.5 & 0.789 \\
\method-mean w/o paired & \xm & 2.535 & 3.3 & 1.7 & 0.592 & 0.285 & 47.4 & 3.1 & 0.787 \\
\method w/o paired & \xm & 2.540 & 3.1 & 1.4 & 0.544 & 0.200 & \second{56.0} & 1.7 & 0.792 \\
\method-mean & \cm & \second{1.223} & \second{53.4} & $-$0.8 & 0.927 & 0.142 & 46.1 & \second{39.4} & 0.787 \\
\ours \textbf{\method} & \cm & \textbf{1.111} & \textbf{57.6} & \textbf{40.2} & \textbf{0.950} & 0.100 & \textbf{66.9} & \textbf{43.2} & 0.787 \\
\bottomrule
\end{tabularx}
\end{table*}

\subsection{Setup}
\label{sec:variants}
\paragraph{Metrics.}
The response error of agent $i$ over its valid times $\mathcal T_i$ is
\begin{equation}
  \mathrm{RE}^i=\frac{1}{|\mathcal T_i|}\sum_{t\in\mathcal T_i}\big\|\hat\Delta^i(t)-\Delta^i(t)\big\|_2 .
  \label{eq:re}
\end{equation}
The primary metric is RE averaged over responsive agents.
A predictor that ignores the plan predicts $\hat\Delta\equiv0$. Relative to this \emph{null predictor}, we report the skill score \emph{skill} $=1-\mathrm{RE}/\mathrm{RE}_{\mathrm{null}}$, as in forecast verification, and \emph{top-mode skill} for $\hat\Delta_{\mathrm{top}}$.
The pretrained \mtr takes no plan and is exactly the null predictor.
The low-response false change (LFC) is the time-averaged $\|\hat\Delta^i\|$ over low-response agents. The area under the receiver operating characteristic curve (AUROC) measures how well the predicted change magnitude separates responsive from low-response agents.
Factual accuracy is measured on \nuplan~\cite{caesar2021nuplan} by the minimum average displacement error over six modes (minADE$_6$).
A plan-blind predictor with diverse modes can cover the plan-$B$ future without changing its forecast, so factual metrics alone do not measure the response.

\paragraph{Models.}
\textbf{\mtr} is the released checkpoint.
\textbf{Pooled} conditions \mtr on the plan following CBP~\cite{tolstaya2021cbp,song2020pip}, adding the pooled plan tokens to the decoder queries through a zero-initialized MLP.
\textbf{Relational} uses the pathway of \cref{sec:method}.
Both are trained only on the factual futures of \nuplan logs and initialize all later models.
\textbf{\method} is trained with \cref{eq:loss}.
\textbf{\method-mean} drops $\mathcal L_{\mathrm{anc}}$ and also applies the prior to the \carla branches, and \textbf{Pooled-mean} uses the same objective on the Pooled structure.
Each of these three paired models has an equal-budget control, marked \textbf{w/o paired}, with the same initialization, \carla branches, \nuplan states, and 3000 updates, and with all terms except $\mathcal L_{\mathrm{resp}}$, $\mathcal L_{\mathrm{anc}}$, and $\mathcal L_{\mathrm{low}}$.
As a stand-in for learned traffic simulators, which are also trained on logs, we re-run \mtr in closed loop (\cref{tab:closed}).

\paragraph{Training and testing.}
Pooled and Relational are trained for 7380 updates. Every later model is initialized from one of them and trained for 3000 updates, a budget selected on validation; each update uses one \carla group with both plans and one \nuplan state.
We use AdamW with a constant learning rate of $10^{-4}$ and weight decay 0.01, and results are averaged over three seeds.
The main comparisons use test set 2, which was held out from the development of every model.
The IDM baseline takes the most likely \mtr mode as each agent's path.
Whenever the planned ego vehicle enters this path ahead of the agent, it re-times the agent's progress with IDM~\cite{treiber2000idm}, whose parameters are fitted on the training groups (Appendix~C).
We bootstrap 95\% confidence intervals (CIs) over layout~clusters.

\subsection{Training on factual futures}
\label{sec:claim1}
Factual supervision does not teach the response at this budget.
Pooled and Relational take the plan as input but are trained only on logged \nuplan states, and they recover 2.8\% and 0.6\% of the response on test set 2 (\cref{tab:main}).
The equal-budget controls continue training on both \carla branches of every pair, yet recover at most 7.4\%.

More capacity, more updates, or a different loss form do not close the gap, and no factual variant trained on the same executions and budget exceeds 14\% in open loop (\cref{tab:closed}).
The controls also fail on their own training groups, where they reach at most 9.4\% and \method 59.1\%.
Doubling the number of updates with \mtr frozen does not help (Appendix~K), and unfreezing the entire \mtr decoder of the null-slot control yields 1.7\% at the same learning rate and 13.9\% at a tenfold lower rate.
A per-branch loss on each branch's probability-weighted mean, with the same gradient budget as $\mathcal L_{\mathrm{resp}}$, reaches 3.6\%, or 5.9\% with one plan per state, so the multimodal form of $\mathcal L_{\mathrm{fact}}$ does not explain the gap.
Every minimizer of this loss also minimizes $\mathcal L_{\mathrm{resp}}$, so the gap arises during optimization. We attribute it to the forecast error shared by both branches, which dominates the factual gradient and cancels in the paired difference, as argued for counterfactual quotient models~\cite{chen2026cqm}.
A gradient decomposition is consistent with this view: at the shared initialization, the factual gradients of the two branches are nearly parallel (median cosine 0.91), and their difference carries 3\% of the gradient energy (Appendix~K).

Single-plan data can teach part of the response when the plan is randomized, because the plan is then independent of the state.
With 0.8 and 2.5 times the paired executions, randomized rollouts reach 13.7\% and 35.1\%, but even the larger model has an RE 0.59\,m above that of \method and recovers only 7.4\% on lane changes, compared with 57.2\%.

Re-running a predictor in closed loop also recovers part of the response, 30.5\% for \mtr and 28.1\% for \method-mean w/o paired.
Low-response agents, however, then drift apart by 0.51 and 1.15\,m between the two rollouts, compared with 0.10--0.14\,m for the paired models, and the same procedure lowers the skill of a paired model to $-21.1\%$ because its history already contains part of the response.

\begin{table}[t]
\centering
\caption{\textbf{Factual alternatives to paired supervision} on \carla test set 2. Data counts collected executions relative to the paired data (four per group), and ``one plan'' trains on one branch per group. Loop is a single pass (open) or re-prediction every second (closed); $10^{-4}$ and $10^{-5}$ are decoder learning rates. Random plans at 2.5$\times$ use 6000 updates, the others 3000. $^\ast$With an action--agent null slot. Skill is in percent, LFC in meters.}
\label{tab:closed}
\setlength{\tabcolsep}{1.2pt}\footnotesize
\begin{tabularx}{\columnwidth}{l cc CCC}
\toprule
Model & Data & Loop & Skill\,$\uparrow$ & AUROC\,$\uparrow$ & LFC\,$\downarrow$ \\
\midrule
\method w/o paired$^\ast$ & 1$\times$ & open & 4.9 & 0.628 & 0.18 \\
\,+ unfrozen decoder, $10^{-4}$ & 1$\times$ & open & 1.7 & 0.829 & 0.02 \\
\,+ unfrozen decoder, $10^{-5}$ & 1$\times$ & open & 13.9 & 0.850 & 0.08 \\
\method-mean w/o paired & 1$\times$ & open & 3.3 & 0.592 & 0.28 \\
\,+ mean loss & 1$\times$ & open & 3.6 & 0.540 & 0.19 \\
\,+ mean loss, one plan & 1$\times$ & open & 5.9 & 0.526 & 0.24 \\
\midrule
Random plans & 0.8$\times$ & open & 13.7 & 0.704 & 0.18 \\
Random plans & 2.5$\times$ & open & 35.1 & 0.848 & 0.25 \\
\midrule
\mtr~\cite{shi2022mtr} & -- & closed & 30.5 & 0.830 & 0.51 \\
\method-mean w/o paired & 1$\times$ & closed & 28.1 & 0.697 & 1.15 \\
\midrule
\ours \textbf{\method} & 1$\times$ & open & \textbf{57.6} & \textbf{0.950} & 0.10 \\
\bottomrule
\end{tabularx}
\end{table}

\begin{figure*}[t]
\centering
\includegraphics[width=\textwidth]{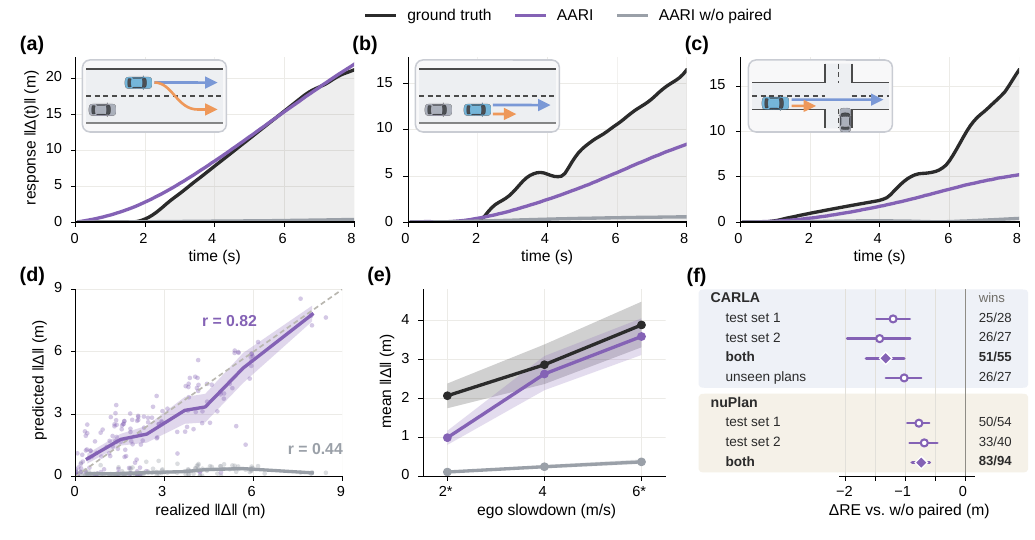}
\caption{\textbf{Predicted and realized responses.} (a--c) Response of one validation agent per interaction type, chosen among the two largest responses of each type, with plan $A$ (blue) and plan $B$ (orange) in the insets. (d) Predicted against realized change on test set 2, with binned means; $r$ is the Pearson correlation over responsive agents. (e) Mean change of following agents for three ego slowdowns, where asterisks mark slowdowns not seen in training. (f) Response error of \method minus that of its control. Bold rows pool two test sets, and wins is the number of clusters in which \method is better. Bands and intervals are 95\% bootstrap intervals.}
\label{fig:results}
\end{figure*}

\subsection{Training on matched pairs}
\label{sec:claim2}
With the paired losses, \method reduces the responsive-agent RE of its equal-budget control by 56\% on test set 2 and 42\% on test set 1, and lowers it in 51 of 55 layout clusters across both test sets (\cref{fig:results}f).
It recovers 57.6\% of the response (\cref{fig:results}a--d), compared with 32.8\% for IDM, and separates responsive from low-response agents with an AUROC of 0.950 (IDM: 0.688).
Its most likely mode recovers 40.2\% on test set 2, more than IDM. On test set 1 it recovers 17.8\%, below the 20.9\% of IDM, and the single IDM trajectory changes low-response agents less (LFC 0.070 vs.\ 0.100\,m).

Label noise is small, as averaging ten perturbed executions per plan changes the labels by 0.01\,m on average. Nor does the repeat gate select easy cases, since on the 22 groups it rejected \method recovers 40.8\% and 66.3\% of the response and the controls at most 8.4\%.

\Cref{tab:ablation} ablates the components in single training runs.
The ablations use a variant with a null slot in the action--agent attention, which lets an agent attend to nothing in the plan; removing this slot improves every metric and gives the final model (first two rows).
Without $\mathcal L_{\mathrm{anc}}$ the most likely mode no longer responds, and without $\mathcal L_{\mathrm{resp}}$ the predicted mean becomes less accurate.
Agent--agent attention adds 2--5 points of skill, with mixed effects on the most likely mode.
Removing $\mathcal L_{\mathrm{low}}$ raises skill by 5--6 points but lets low-response agents move 0.29\,m instead of 0.12\,m.

\begin{table}[t]
\centering
\caption{\textbf{Ablation of \method}, with one training run per variant (three-seed means of \method are in \cref{tab:main}). Rows below the line remove one component from the variant with an action--agent null slot. Skill and top-mode skill are in percent and LFC in meters; the \nuplan column gives the minADE$_6$ of moving agents.}
\label{tab:ablation}
\setlength{\tabcolsep}{1.4pt}\small
\begin{tabularx}{\columnwidth}{l CC CCC c}
\toprule
& \multicolumn{2}{c}{Validation} & \multicolumn{3}{c}{Test set 2} & \nuplan \\
\cmidrule(lr){2-3}\cmidrule(lr){4-6}\cmidrule(lr){7-7}
Variant & Skill\,$\uparrow$ & Top\,$\uparrow$ & Skill\,$\uparrow$ & Top\,$\uparrow$ & LFC\,$\downarrow$ & minADE$_6$\,$\downarrow$ \\
\midrule
\ours \textbf{\method} & 56.9 & 39.0 & 60.6 & 50.6 & 0.101 & 0.784 \\
+ null slot & 50.0 & 33.4 & 53.2 & 29.5 & 0.122 & 0.790 \\
\midrule
w/o $\mathcal L_{\mathrm{anc}}$ & 43.6 & 6.6 & 53.1 & 1.2 & 0.148 & 0.786 \\
w/o $\mathcal L_{\mathrm{resp}}$ & 33.7 & 22.6 & 41.3 & 32.9 & 0.125 & 0.792 \\
w/o agent--agent & 44.7 & 32.1 & 50.7 & 33.5 & 0.118 & 0.799 \\
w/o $\mathcal L_{\mathrm{low}}$ & 55.9 & 44.5 & 58.2 & 44.9 & 0.293 & 0.783 \\
\bottomrule
\end{tabularx}
\end{table}

The response also generalizes to plans never seen in training.
From the states of test set 2, we executed two new plans per interaction type: following slowdowns of 2 and 6\,m/s instead of 4, intersection slowdowns of 1 and 3\,m/s instead of 2, a left lane change, and a right lane change 1\,s later. Of the 136 resulting groups, 115 are admitted.
Without retraining, \method recovers 43.5\% of the response, compared with 1.5\% for its control (\cref{fig:results}f) and 31.3\% for IDM.
Its predicted change grows with the size of the slowdown, as does the realized change (\cref{fig:results}e).
Its most likely mode, however, recovers 26.5\%, below the 31.3\% of IDM (Appendix~J).

\subsection{Where the response appears}
\label{sec:claim3}
\method-mean also recovers much of the response, but in a different way.
We split the predicted change into a part that moves the 64 candidates at fixed probabilities and a part that redistributes probability among them. For \method-mean, these parts have mean norms of 0.11 and 2.01\,m.
When its probabilities are frozen at their plan-$A$ values, its RE rises to 2.55\,m, close to the 2.62\,m of the null predictor.
\method-mean therefore responds only through its mixture weights, so its most likely mode has a skill of $-0.8\%$, and the six modes predicted for plan $A$ are as close to the plan-$B$ endpoint as those predicted for plan $B$.

\begin{figure}[t]
  \centering
  \includegraphics[width=\columnwidth]{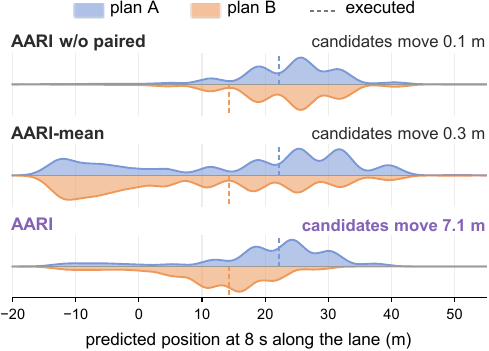}
  \caption{\textbf{Where the response appears.} Predicted distribution of the 8\,s position of one responsive agent along its lane under plan $A$ (up) and plan $B$ (down), obtained by placing a 2\,m Gaussian kernel on each of the 64 candidates, weighted by its probability. Dashed lines mark the positions the agent reached under each plan.}
  \label{fig:cand}
\end{figure}

The candidate-level loss changes this, as \cref{fig:cand} illustrates for one agent.
Across responsive agents, the candidates of \method move by 1.31\,m between the plans, and its RE rises only to 1.29\,m when its probabilities are frozen.
Its six modes cover the realized plan-$B$ endpoint within 2\,m for 66.9\% of responsive agents, the highest of all models (next best 56.0\%, \method-mean 46.1\%).

\subsection{Transfer across driving policies}
\label{sec:claim4}
To test whether the learned magnitudes are specific to the training controller, we switch the surrounding agents' controller at $t{=}0$, so that the inputs are identical across controllers.
Under unseen conservative and aggressive Traffic Manager settings on the scenes of test set 1, \method still ranks responsive agents well, with an AUROC of 0.878 and 0.797 compared with 0.875 under the default controller.
The predicted magnitudes, however, do not transfer.
A conservative follower changes its future by 1.15\,m when the ego vehicle brakes, whereas \method predicts 3.12\,m. Overall, its skill is $-34.6\%$ under the conservative and 23.2\% under the aggressive controller (Appendix~K).

\subsection{Matched interventions on \nuplan logs with IDM agents}
\label{sec:nuplan}
Finally, we apply the protocol to \nuplan logs~\cite{caesar2021nuplan}. The surrounding vehicles follow the map's lanes under IDM~\cite{treiber2000idm} with per-vehicle parameters, and three slightly perturbed executions per plan replace the repeat gate.
Plan $A$ replays the logged ego trajectory, and plan $B$ brakes to a stop after 0.5\,s.
We keep states in which a moving vehicle directly follows the ego vehicle at $t{=}0$ and split by log into 332 training groups from 145 logs and 150 test groups from 64 other logs.
\method and its equal-budget factual control start from Relational and are trained for 3000 updates.
\method lowers the responsive RE of \method w/o paired from 4.37 to 3.60\,m ($\Delta\mathrm{RE}=-0.77$\,m, 95\% CI $[-0.97,-0.60]$).
It recovers 16.2\% of the response, whereas \method w/o paired is worse than predicting no change ($-1.8\%$), and it ranks responsive agents with an AUROC of 0.835 compared with 0.649.
The gain holds on a second test set of 120 groups from later logs ($\Delta\mathrm{RE}=-0.68$\,m, 95\% CI $[-0.93,-0.47]$).
At the same time, factual accuracy degrades, with a minADE$_6$ of 1.36\,m compared with 1.22\,m for \method w/o paired and 2.30\,m for \mtr, and coverage is slightly lower (48.0\% vs.\ 49.4\%; Appendix~H).

\section{Conclusion}
\label{sec:conclusion}

Driving logs record one future per state, so a forecaster trained on them can ignore the plan it is conditioned on.
Matched interventions supply the missing future by executing two plans from the same simulator state, each twice so that spontaneous switches are not taken for responses.
Supervising the difference between their forecasts makes a frozen \mtr respond to the plan: in unseen towns, \method recovers 43--58\% of the response, whereas a control trained on the same executions and budget recovers at most 14\%, and single-plan rollouts with 2.5 times as many executions recover 35\%.
The benefit extends to unseen plans and \nuplan logs with IDM agents.
Action-conditioned world models may share both the shortcut and the remedy.

\section*{LLM Usage Statement}
We used Claude (Anthropic) to edit and refine author-written text, related work, figures, and data descriptions, and Codex (OpenAI) as a coding agent to implement the code and run the experiments as we directed. We developed the research question, method, and study design, verified all results and references, and take full responsibility for~the~work.

\section*{Acknowledgments}
The National Natural Science Foundation of China (Grant No.~62573318) and the Fundamental Research Funds for the Central Universities of China supported this work.

{
    \small
    \bibliographystyle{ieeenat_fullname}
    \bibliography{main}
}

\clearpage
\appendix
\setcounter{table}{0}
\setcounter{figure}{0}
\setcounter{equation}{0}
\renewcommand{\thetable}{S\arabic{table}}
\renewcommand{\thefigure}{S\arabic{figure}}
\renewcommand{\theequation}{S\arabic{equation}}
\begin{center}{\Large\bfseries Appendix}\end{center}
\renewcommand{\thetable}{S\arabic{table}}
\renewcommand{\thefigure}{S\arabic{figure}}
\renewcommand{\theequation}{S\arabic{equation}}

\section{Protocol}
\label{sup:protocol}

\paragraph{Simulation.}
\carla 0.9.16 runs in synchronous mode with a fixed 0.05\,s step, physics substepping at 0.01\,s (at most ten substeps), and no rendering.
Before each branch the world is reloaded, the Traffic Manager seed is set, the actors are spawned in a fixed order, and 30 warm-up ticks are executed; 11 history frames (1.1\,s) are then recorded, followed by 80 future frames (8\,s) at 10\,Hz.
Each group contains one ego vehicle and four surrounding agents.

\paragraph{Gates.}
A group is admitted only if
(i) position, velocity, and heading histories are identical across all four branches;
(ii) both plans satisfy the curvature and kinematic feasibility checks and are tracked within the protocol's position, heading, velocity, and timing tolerances;
(iii) the executed ego trajectories under $A$ and $B$ differ by at least 0.5\,m, and a planned lane change is actually executed;
(iv) no collision occurs; and
(v) for both $(A,\Arep)$ and $(B,\Brep)$, over four agents and 80 frames, the maximum 3D position deviation is at most 0.1\,m, its 95th percentile at most 0.03\,m, and the maximum 3D velocity deviation at most 0.1\,m/s.
Rejected groups are discarded and not re-executed, which avoids selecting on simulator switching.

\paragraph{Labels.}
Agents are labeled responsive, low-response, or uncertain by the thresholds of Sec.~3.4, and uncertain agents are excluded from all metrics.
Test set 1 has 131 responsive, 202 low-response, and 3 uncertain agents, and test set 2 has 159, 113, and 0.

\paragraph{Splits and sampling.}
A layout cluster is a road identifier (lane change, following) or a junction identifier (intersection).
One in five clusters of each town and type is assigned to validation deterministically.
Because the assignment depends on the interaction type, one road can serve one type in training and another in validation.
Training collection capped each cluster and type at 15 groups (5 for validation) and stopped when targets of 150 lane-change, 150 following, and 100 new intersection groups were met or clusters were exhausted.
Town10HD contributes 42 training and 9 validation groups.
For each test town and type, clusters are ordered deterministically, and the first six with at least one candidate are used.
Each cluster contributes at most three groups, and a rejected candidate is replaced by the next candidate of the same cluster, with at most six attempts per cluster and type.
Both test sets follow this rule, and Town07 has no cluster that admits a lane change under it.

\paragraph{Test sets.}
Test set 1 was available while the candidate-level loss was designed. Test set 2 was collected after all models were fixed and is used for all main comparisons.

\section{Collection statistics}
\label{sup:stats}

\begin{figure*}[t]
\centering
\includegraphics[width=\textwidth]{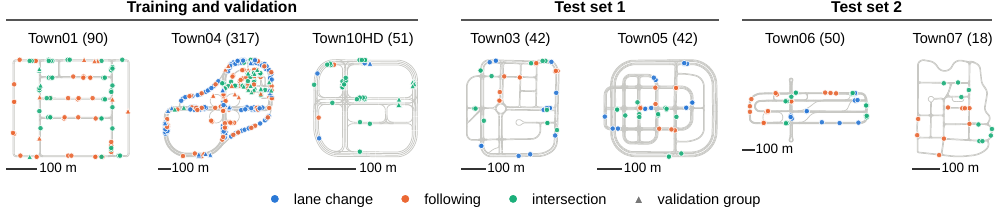}
\caption{\textbf{Road networks and admitted groups} in the seven \carla towns (number of groups in brackets). Each marker is the ego position at $t{=}0$, colored by interaction type; triangles are validation groups. The two test sets use towns that never appear in training.}
\label{fig:supp_towns}
\end{figure*}

\begin{table}[h]
\centering
\caption{Attempts / admitted groups for newly collected groups. Rejection reasons can co-occur.}
\label{tab:funnel}
\setlength{\tabcolsep}{4pt}\small
\begin{tabular}{l l ccc}
\toprule
Split & Town & Lane ch. & Following & Inters. \\
\midrule
Train & Town04 & 165 / 150 & 115 / 87 & 78 / 36 \\
Train & Town01 & -- & 64 / 35 & 62 / 43 \\
Val.  & Town04 & 21 / 20 & 14 / 9 & 20 / 15 \\
Val.  & Town01 & -- & 13 / 8 & 7 / 4 \\
Test 1 & Town05 & 20 / 18 & 23 / 9 & 25 / 15 \\
Test 1 & Town03 & 23 / 18 & 19 / 11 & 25 / 13 \\
\midrule
\multicolumn{2}{l}{Total (first collection)} & \multicolumn{3}{c}{694 / 491} \\
\midrule
Test 2 & Town06 & 21 / 15 & 23 / 17 & 20 / 18 \\
Test 2 & Town07 & -- & 17 / 9 & 21 / 9 \\
\midrule
\multicolumn{2}{l}{Total (test set 2)} & \multicolumn{3}{c}{102 / 68} \\
\bottomrule
\end{tabular}
\end{table}

\begin{figure}[t]
\centering
\includegraphics[width=\columnwidth]{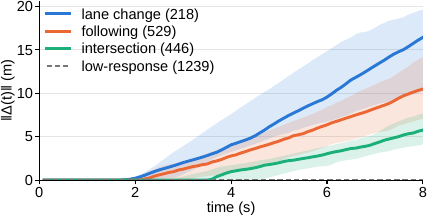}
\caption{Realized response of responsive agents in all admitted groups by interaction type (median and interquartile range; number of agents in brackets). The dashed line is the median over all low-response agents, whose futures under the two plans differ by at most 1.01\,mm (RMS).}
\label{fig:supp_resp}
\end{figure}

Training uses 351 new groups and 42 Town10HD groups (393; 153 lane change, 124 following, 116 intersection), and validation 56 new and 9 Town10HD groups (65); \cref{fig:supp_towns} shows where all admitted groups lie.
Plan feasibility is the most common rejection reason.
In the first collection, repeat failures occurred on the $(A,\Arep)$ pair in 40 attempts and on the $(B,\Brep)$ pair in 34, and 29 of these 34 had passed on $(A,\Arep)$; in test set 2, Town07 intersections were limited mainly by collisions and plan tracking on its narrow rural junctions.
In lane-change groups about one of four agents is responsive, while 60--75\% of agents respond in following and intersection groups over all admitted groups.
Responses appear after about 2\,s and reach a median of 16.4, 10.5, and 5.8\,m at 8\,s in lane-change, following, and intersection groups (\cref{fig:supp_resp}).

\begin{figure}[t]
\centering
\includegraphics[width=\columnwidth]{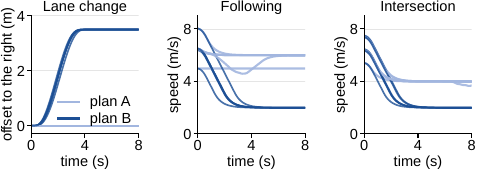}
\caption{Plans $A$ and $B$ in 18 test groups, three per test set and interaction type: lateral offset of plan $B$ from plan $A$ for lane changes, and speed for following and intersection groups.}
\label{fig:supp_plans}
\end{figure}

\paragraph{Plans.}
Plan $A$ keeps the lane; plan $B$ changes to the right lane (lane change) or lowers the target speed (following: by 4\,m/s; intersection: by 2\,m/s); the reference deceleration of either plan never exceeds 2\,m/s$^2$.
\Cref{tab:plans} gives the resulting differences, which are similar across training and both test sets, and \cref{fig:supp_plans} shows the plans of 18 test~groups.

\begin{table*}[t]
\centering
\caption{Plan differences (medians over groups). Lateral: maximum distance between the plans; endpoint: $B-A$ progress along plan $A$'s path at 8\,s; $\Delta v_{\max}$: maximum speed difference between the plans; executed: maximum distance between the executed ego trajectories.}
\label{tab:plans}
\setlength{\tabcolsep}{6pt}\small
\begin{tabular}{l l cccc}
\toprule
Type & Split & lateral (m) & endpoint (m) & $\Delta v_{\max}$ (m/s) & executed (m) \\
\midrule
Lane ch. & train / T1 / T2 & 3.50 / 3.50 / 3.50 & $-$0.4 / $-$0.5 / $-$0.4 & 0 & 3.5 / 3.6 / 3.5 \\
Follow.  & train / T1 / T2 & 0.01 / 0.26 / 0.00 & $-$23.6 / $-$25.3 / $-$25.5 & 4.0 & 22.7 / 24.5 / 24.7 \\
Inters.  & train / T1 / T2 & 0.00 / 0.04 / 0.48 & $-$11.9 / $-$11.9 / $-$11.7 & 2.0 & 11.5 / 11.3 / 10.7 \\
\bottomrule
\end{tabular}
\end{table*}

\section{Training details}
\label{sup:training}

\paragraph{Model.}
\method has 520{,}256 trainable parameters; the frozen \mtr has about 65.8M.
For each prediction target, the ego plan is expressed in the target's frame, as are all agents and map elements of that target's input row in \mtr.
The plan is sampled at 0.5, 1.0, \dots, 8.0\,s, and each of the 16 tokens $(x,y,\sin\psi,\cos\psi,v_x,v_y,t)$ is encoded by a $7{\to}64{\to}64$ MLP with a tanh activation.
Each agent forms a 64-d query from its frozen encoder feature (256-d), its last observed state (7-d), and the mean map feature of the row (256-d), and reads the plan tokens by single-head action--agent attention.
One round of single-head agent--agent attention, whose queries and keys combine each agent's frozen feature with its own message, adds the messages of the other agents, with a zero null slot.
In each of the six decoder layers, the 512-d query attends over the agent messages (with a zero null slot), and a $64{\to}512$ projection of the result is added to the query; the layers have 74{,}240 parameters each and the relational module 74{,}816.
\mtr stays in evaluation mode throughout.
Pooled and Relational are trained on \nuplan futures for three epochs (7380 updates) and initialize the paired models and their controls.
Pooled encodes each of the 16 plan tokens with the same $7{\to}64{\to}64$ encoder (4672 parameters), averages them under the validity mask, and in each of the six decoder layers concatenates the 512-d query with the 64-d pooled plan and adds the output of a $576{\to}82{\to}64{\to}512$ MLP with tanh activations and a zero-initialized last layer (85{,}906 parameters per layer), for 520{,}108 trainable parameters in total.

\paragraph{\nuplan states.}
Training uses 2460 cached \nuplan states from 36 logs; evaluation uses 287 states from three other logs (\texttt{2021.06.09.11.54.15\_veh-12\_04366\_04810}, \texttt{2021.06.09.14.58.55\_veh-35\_01894\_02311}, \texttt{2021.08.17.17.17.01\_veh-45\_02314\_02798}), with no log in common.
Logs are assigned to the two sets by log name, and states are taken in the official scenario order.
Of the 9474 evaluation targets, 4090 lack a complete 8\,s future; 2084 move at least 5\,m and 379 move less than 0.5\,m.
The main text reports the moving agents, on which the models differ; on stationary agents all models have a minADE$_6$ of 0.06--0.07\,m.

\paragraph{Losses.}
$\mathcal L_{\mathrm{fact}}$ is the \mtr loss without change: Gaussian-mixture regression, velocity, and classification terms over the six decoder layers, plus the dense future loss.
$\mathcal L_{\mathrm{resp}}$ applies a smooth-$\ell_1$ loss with $\beta{=}1$\,m to the $x$ and $y$ errors of the predicted difference, averaged over valid time steps and targets.
$\mathcal L_{\mathrm{prior}}$ and $\mathcal L_{\mathrm{low}}$ compare two six-mode predictions with a probability-weighted MMD whose RBF kernel acts on the time-averaged squared distance between two trajectories, with a bandwidth of 1\,m; $\mathcal L_{\mathrm{low}}$ averages both directions, each with the gradient stopped through the other plan.
In \carla inputs, the map provides lane centerlines and road edges, all actors are vehicles, and the ego vehicle is an input agent but not a prediction target.

\paragraph{Loss weights.}
Each auxiliary weight follows one rule, $\lambda=0.1\cdot\mathrm{median}\|\nabla\mathcal L_{\mathrm{fact}}\|/\mathrm{median}\|\nabla\mathcal L_{\mathrm{aux}}\|$, with gradient norms measured on all training pairs at the start of paired training (the Relational checkpoint).
This gives $\lambda_{\mathrm{resp}}{=}12.37$, $\lambda_{\mathrm{low}}{=}5883.7$, $\lambda_{\mathrm{prior}}{=}56.35$, $\lambda_{\mathrm{anc}}{=}42.76$ ($\sigma{=}2$\,m), and, for the mean-loss controls, $\lambda_{\mathrm{mean}}{=}2.15$.

\paragraph{Controls.}
Pooled-mean w/o paired and \method-mean w/o paired use the losses of Pooled-mean and \method-mean without $\mathcal L_{\mathrm{resp}}$ and $\mathcal L_{\mathrm{low}}$.
\method w/o paired uses the pathway of \method and applies $\mathcal L_{\mathrm{prior}}$ to \nuplan only, as \method does. Rows marked ``null slot'' use a control whose action--agent attention keeps a null slot.
The mean-loss controls of Table~2 add $\lambda_{\mathrm{mean}}\,[\tfrac12\mathcal L_{\mathrm{mean}}(u_1)+\tfrac12\mathcal L_{\mathrm{mean}}(u_2)]$ to \method-mean w/o paired, where $\mathcal L_{\mathrm{mean}}(u)$ is the error of the probability-weighted mean of the 64 candidates against the realized future of rollout $u$.
In ``+ mean loss'', $u_1$ and $u_2$ are the two branches of one group, and the loss is computed for each separately without forming a difference of means.
In ``+ mean loss, one plan'', each group contributes one fixed branch for the whole run, and the two rollouts of an update come from different groups, so no state is ever seen under both plans.
Both keep two \carla rollouts and one \nuplan state per update.

\paragraph{IDM rule.}
For each agent, the path is the most likely \mtr mode.
Whenever the planned ego trajectory enters that path ahead of the agent, progress along it is re-timed with the Intelligent Driver Model (maximum braking 4\,m/s$^2$, exponent 4, step 0.1\,s), and the prediction is a single trajectory per plan.
The four remaining parameters are chosen on the 393 training groups by grid search over desired headway $\{0.8,1.0,1.2,1.5,2.0\}$\,s, minimum gap $\{1,2,3,4\}$\,m, maximum acceleration $\{1.0,1.5,2.0,2.5\}$\,m/s$^2$, and comfortable deceleration $\{1.5,2,3,4\}$\,m/s$^2$ (320 settings), minimizing responsive-agent RE.
The selected setting (1.0\,s, 4\,m, 1.0\,m/s$^2$, 1.5\,m/s$^2$) gives a training RE of 2.03\,m, and the five best settings differ by less than 0.02\,m.
Tables marked ``IDM, fixed'' use hand-set parameters instead (1.5\,s, 2\,m, 1.5\,m/s$^2$, 2\,m/s$^2$), which give a test-set-2 skill of 32.1\%, against 32.8\% for the fitted rule.

\paragraph{Budget.}
We chose the budget on validation with separate runs of \method-mean, whose responsive-agent RE fell from 2.105\,m to 1.579\,m between 1000 and 3000 updates while the \nuplan minADE$_6$ changed by 0.8\%.
The largest budget was applied to all models; the 6000-update rows of \cref{tab:ablation_val} continue the budget runs for 3000 more updates.

\paragraph{Seeds and determinism.}
Seeds change the data order, and initializations come from the shared factual stage.
Runs are reproducible up to the floating-point accumulation order of the attention kernels.
All runs use one RTX 4090 GPU; training \method for 3000 updates takes 77--107 minutes.

\section{Metric definitions}
\label{sup:metrics}

\paragraph{Response metrics.}
RE is the mean over valid future frames of $\|\hat\Delta(t)-\Delta(t)\|$, averaged over responsive agents; skill is $1-\mathrm{RE}/\mathrm{RE}_{\mathrm{null}}$, where the null predictor predicts no change.
The mean-based response uses the probability-weighted means of the 64 raw candidates; the top-mode response uses the most likely of the six NMS modes under each plan.
AUROC ranks responsive against low-response agents by the predicted response magnitude; LFC is the mean predicted change of low-response agents.

\paragraph{Mode metrics.}
Coverage@2\,m is the share of responsive agents for which the minimum endpoint distance of the six plan-$B$ modes to the realized plan-$B$ endpoint is at most 2\,m.

\paragraph{Decomposition.}
With candidates $\hat y_{b,k}$ and probabilities $\pi_{b,k}$ indexed by intention query, the mean response splits exactly into
$\hat\Delta=\sum_k \pi_{A,k}(\hat y_{B,k}-\hat y_{A,k})+\sum_k(\pi_{B,k}-\pi_{A,k})\,\hat y_{B,k}$,
that is, candidate movement at frozen plan-$A$ probabilities plus probability redistribution.
We report the mean norm of each term over valid frames and responsive agents, and the RE of the first term alone, which we call the~frozen-probability~RE.

\paragraph{Closed-loop re-prediction.}
From the recorded history, each model predicts, every agent advances along its most likely mode for $\delta$ seconds, the ego vehicle advances along its executed trajectory, and the model is re-run on the last 11 frames (recorded and rolled) with the remaining part of the plan, until 8\,s.
No realized agent future enters after $t{=}0$.
On test set 1, the shorter interval is worse for every model (\cref{tab:closed_t1}), so the main text uses $\delta{=}1.0$\,s, the stronger baseline.
On test set 2, a paired model (the variant with an action--agent null slot) re-run closed-loop has a skill of $-21.1\%$ (AUROC 0.824, LFC 1.55\,m), because its history already contains part of the response, which it adds again.

\begin{table}[h]
\centering
\caption{Closed-loop re-prediction on test set 1 with re-prediction interval $\delta$ (skill / LFC in m; three seeds; \mtr is deterministic).}
\label{tab:closed_t1}
\setlength{\tabcolsep}{4pt}\small
\resizebox{\columnwidth}{!}{\begin{tabular}{l ccc}
\toprule
Model & single pass & $\delta{=}0.5$\,s & $\delta{=}1.0$\,s \\
\midrule
\mtr          & 0.0\% / 0     & 7.0\% / 1.14     & 17.1\% / 1.19 \\
\method-mean w/o paired & 3.1\% / 0.21  & $-$3.0\% / 1.87  & 19.4\% / 1.28 \\
\method-mean  & 39.4\% / 0.29 & $-$42.2\% / 1.90 & $-$10.5\% / 1.55 \\
\bottomrule
\end{tabular}}
\end{table}

\section{Selecting the candidate-level objective}
\label{sup:selection}
Starting from \method-mean, we compared the variants in \cref{tab:selection}, each trained with one seed from Relational with the data order of \method-mean.
They were scored on validation by $S=\frac12(\text{mean-based skill}+\text{top-mode skill})$, were admissible only if the \nuplan minADE$_6$ of moving agents stayed within $1.03\times$ that of \mtr, and had to improve $S$ by at least 0.05.
Unfreezing \mtr's final prediction head scored highest but degraded factual accuracy beyond this limit, so the variant with $\mathcal L_{\mathrm{anc}}$ was kept.
Removing the null slot from its action--agent attention raised $S$ further to 0.480 within the limit, and this variant is \method; both were trained with three seeds.

\begin{table}[h]
\centering
\caption{Selection of the objective on validation (one seed). The \nuplan column gives the minADE$_6$ of moving agents (limit~0.817\,m).}
\label{tab:selection}
\setlength{\tabcolsep}{3pt}\small
\resizebox{\columnwidth}{!}{\begin{tabular}{l cccccc}
\toprule
& skill & top & AUROC & LFC & $S$ & \nuplan \\
\midrule
\method-mean & 46.4\% & 9.2\%  & 0.862 & 0.136 & 0.278 & 0.786 \\
\,+ prior on \nuplan only & 43.6\% & 6.6\%  & 0.846 & 0.156 & 0.251 & 0.786 \\
\,+ $\mathcal L_{\mathrm{anc}}$ & 50.0\% & 33.4\% & 0.882 & 0.121 & 0.417 & 0.790 \\
\,+ trainable final head & 58.9\% & 36.2\% & 0.897 & 0.145 & 0.475 & 0.829 \\
\,+ $\mathcal L_{\mathrm{anc}}$, w/o null slot (\method) & 56.9\% & 39.0\% & 0.869 & 0.124 & \textbf{0.480} & 0.784 \\
\bottomrule
\end{tabular}}
\end{table}

\section{Label noise and repeat-rejected groups}
\label{sup:late}
\paragraph{Ten executions per plan.}
Every test group, including the 22 rejected only by the repeat gate (14 and 8 on the two test sets), was executed ten more times per plan with the ego spawn shifted along its normal by $\{0, 0, \pm0.1, \pm0.3, \pm1, \pm3\}$\,mm.
The target $\bar\Delta$ is the mean over the ten plan-$B$ executions minus the mean over the ten plan-$A$ executions; rejected groups are labeled by the rule of Sec.~3.4, with the spread among executions of the same plan as the noise term.
On admitted groups, the single-pair labels agree with $\bar\Delta$ to within centimeters (\cref{tab:reexec}), even though a quarter to a third of responsive agents switch at least once among the ten executions.
\Cref{tab:rejected} evaluates all models on the rejected groups.

\begin{table}[h]
\centering
\caption{Ten perturbed executions per plan. Floor: mean over responsive agents of $\|\Delta_{\mathrm{single}}-\bar\Delta\|$. Switch: share of agents whose executions of one plan differ by more than 0.1\,m.}
\label{tab:reexec}
\setlength{\tabcolsep}{3pt}\small
\resizebox{\columnwidth}{!}{\begin{tabular}{l cc cc}
\toprule
& \multicolumn{2}{c}{Test 1} & \multicolumn{2}{c}{Test 2} \\
\cmidrule(lr){2-3}\cmidrule(lr){4-5}
& admitted & rejected & admitted & rejected \\
\midrule
Groups / responsive agents & 84 / 131 & 14 / 28 & 68 / 159 & 8 / 21 \\
Floor (m)                  & 0.010 & -- & 0.007 & -- \\
Switch, responsive         & 32.8\% & 60.7\% & 26.4\% & 38.1\% \\
Switch, low-response       & 0\% & 4.3\% & 0\% & 12.5\% \\
\bottomrule
\end{tabular}}
\end{table}

\begin{table}[h]
\centering
\caption{Skill / AUROC against the ten-execution response $\bar\Delta$ on admitted and repeat-rejected groups (three-seed means). On admitted groups, the values are within 0.1 points of Tables~1 and~2.}
\label{tab:rejected}
\setlength{\tabcolsep}{2.5pt}\footnotesize
\resizebox{\columnwidth}{!}{\begin{tabular}{l cc cc}
\toprule
& \multicolumn{2}{c}{Test 1} & \multicolumn{2}{c}{Test 2} \\
\cmidrule(lr){2-3}\cmidrule(lr){4-5}
Model & admitted & rejected & admitted & rejected \\
\midrule
IDM                 & 20.9 / .726 & 9.1 / .637  & 32.8 / .688 & 40.8 / .667 \\
Pooled-mean w/o paired & 6.5 / .750  & 5.9 / .710  & 7.4 / .747  & 8.4 / .732 \\
\method-mean w/o paired & 3.1 / .610  & 3.6 / .598  & 3.3 / .592  & 6.1 / .395 \\
\method w/o paired, null slot & 3.9 / .557  & 2.8 / .581  & 4.9 / .628  & 5.9 / .476 \\
Random plans, 0.8$\times$ & 7.2 / .716 & 5.3 / .608  & 13.7 / .704 & 16.0 / .621 \\
Pooled-mean         & 36.8 / .866 & 35.2 / .823 & 48.5 / .931 & 64.7 / .800 \\
\method-mean        & 39.5 / .883 & 36.0 / .837 & 53.4 / .927 & 68.0 / .742 \\
\method             & 43.2 / .875 & 40.8 / .867 & 57.6 / .950 & 66.3 / .736 \\
\bottomrule
\end{tabular}}
\end{table}

\section{Single-plan rollouts with random plans}
\label{sup:single}
The ``Random plans'' models of Table~2 use fresh states from the training clusters of the training towns, each executed once under plan $A$ or plan $B$ chosen at random, in the type proportions of the paired data until a type's candidates ran out.
This gives 1249 states (612 lane change, 496 following, 141 intersection), or 0.8 times the paired executions, and 3911 states (1786, 1984, 141), or 2.5 times.
The models use the recipe of ``+ mean loss, one plan'' from Relational (3000 and 6000 updates, three seeds), and every update draws two rollouts of different states and one \nuplan state, so no state is ever seen under both plans.
\Cref{tab:single} gives the results by type, and the \nuplan minADE$_6$ of moving agents stays at 0.783 and 0.782\,m (\method: 0.787\,m).

\begin{table}[h]
\centering
\caption{Single-plan rollouts with random plans against \method on test set 2 (three seeds), with skill by type and AUROC and LFC over all types.}
\label{tab:single}
\setlength{\tabcolsep}{3pt}\footnotesize
\resizebox{\columnwidth}{!}{\begin{tabular}{l ccc cc}
\toprule
Model & Lane ch. & Follow. & Inters. & AUROC & LFC \\
\midrule
Random plans, 0.8$\times$ (3000 upd.) & $-$0.3\% & 20.3\% & 8.7\% & 0.704 & 0.18 \\
Random plans, 2.5$\times$ (6000 upd.) & 7.4\% & 47.1\% & 27.8\% & 0.848 & 0.25 \\
\method (393 groups, 3000 upd.)  & 57.2\% & 64.8\% & 38.7\% & 0.950 & 0.10 \\
\bottomrule
\end{tabular}}
\end{table}

\section{\nuplan with IDM agents}
\label{sup:idm}
Scenes come from \nuplan training and validation logs that are not among the cached states, and logs are assigned to training, validation, and test (20\%), so no log contributes to two splits.
A state is kept if, at $t{=}0$, a vehicle 0--50\,m behind the ego vehicle, within 4\,m laterally and 45$^\circ$ in heading, drives at least 3\,m/s on the ego lane or on a lane leading into it within 50\,m, has the ego vehicle as its IDM leader, and keeps a time headway of at least 2.5\,s.
Each log contributes at most six states, at least 15\,s apart.
Vehicles within 100\,m of the ego vehicle are driven by the \nuplan IDM agents with per-vehicle parameters drawn from a seed of the scene and vehicle: desired speed 0.8--1.2 times the initial speed, headway 1.0--2.0\,s, minimum gap 2--5\,m, comfortable deceleration 1.5--3.0\,m/s$^2$, maximum acceleration 1.0--2.0\,m/s$^2$.
The ego vehicle follows plan $A$ (the logged future) or plan $B$ (logged speed for 0.5\,s, then 3.5\,m/s$^2$ to a stop) exactly, and each plan is executed three times with the plan shifted along its normal by $\{0,\pm10\}$\,mm.
Labels follow Sec.~3.4, except that responsive agents must also change their 8\,s future by at least 1.0\,m RMS and agents below 0.5\,m count as low-response.
A group is excluded if any vehicle overlaps the ego vehicle in any execution and vehicles that the simulator does not initialize or removes are kept as inputs and excluded from losses and metrics.
Collection yielded 332 training groups (145 logs), 30 validation groups (14 logs), and 150 test groups (64 logs).
Training starts from Relational and uses the \carla objective and coefficients with the two plans of each \nuplan group in place of a \carla group and without the terms on cached \nuplan states ($\mathcal L_{\mathrm{fact}}(z)$, $\mathcal L_{\mathrm{prior}}(z)$).
The final checkpoint after 3000 updates is evaluated.
The factual minADE$_6$ of \method is 1.36 and 1.37\,m on the two test sets, against 1.22\,m for \method w/o paired and 2.30 and 2.06\,m for \mtr.
A second test set of 120 groups was collected from further logs of the test split, with no log shared with any other split or with the cached \nuplan states, and all models were evaluated on it as trained.

\begin{table}[h]
\centering
\caption{\nuplan with IDM agents (three-seed means; \mtr is deterministic). Test 1: 150 groups, 64 logs, 118 responsive and 2033 low-response vehicles; test 2: 120 groups, 96 responsive and 1593 low-response vehicles. Skill and $\Delta$RE are computed from unrounded values. \method minus \method w/o paired: test 1 $\Delta$RE $-0.77$\,m, 95\% CI $[-0.97,-0.60]$, 50 of 54 logs; test 2 $-0.68$\,m, $[-0.93,-0.47]$, 33 of 40.}
\label{tab:idm}
\setlength{\tabcolsep}{2.5pt}\footnotesize
\resizebox{\columnwidth}{!}{\begin{tabular}{l ccccccc}
\toprule
Model & RE & skill & top & AUROC & LFC & cov. & minADE$_6$ \\
\midrule
\multicolumn{8}{l}{\emph{Test 1}} \\
\mtr (null)              & 4.29 & 0.0\%     & 0.0\%     & 0.500 & 0    & 28.8\% & 2.30 \\
\method w/o paired       & 4.37 & $-$1.8\%  & $-$3.9\%  & 0.649 & 0.33 & 49.4\% & 1.22 \\
\method                  & 3.60 & 16.2\%    & 3.9\%     & 0.835 & 0.25 & 48.0\% & 1.36 \\
\midrule
\multicolumn{8}{l}{\emph{Test 2}} \\
\mtr (null)              & 3.79 & 0.0\%     & 0.0\%     & 0.500 & 0    & 35.4\% & 2.06 \\
\method w/o paired       & 3.83 & $-$1.1\%  & $-$2.1\%  & 0.677 & 0.33 & 51.7\% & 1.22 \\
\method                  & 3.14 & 17.0\%    & 5.2\%     & 0.836 & 0.24 & 54.9\% & 1.37 \\
\bottomrule
\end{tabular}}
\end{table}

\section{Paired comparison per test set}
\label{sup:pertest}
\Cref{tab:pertest} lists the comparison of Fig.~4f for each test set; the pooled rows resample clusters (\carla) or logs (\nuplan) from the union of both test sets, which share none of their clusters or logs.

\begin{table*}[t]
\centering
\caption{Responsive-agent RE of \method minus \method w/o paired (m, three-seed means), with 95\% cluster-bootstrap intervals over 10{,}000 resamples. Wins count clusters (\carla) or logs (\nuplan).}
\label{tab:pertest}
\setlength{\tabcolsep}{6pt}\small
\begin{tabular}{l rcrc}
\toprule
Test set & resp. & $\Delta$RE [95\% CI] & wins & skill \method\,/\,w/o paired \\
\midrule
\carla test set 1 (Town03, 05) & 131 & $-1.21$ $[-1.48,-0.93]$ & 25/28 & 43.2\,/\,1.7\% \\
\carla test set 2 (Town06, 07) & 159 & $-1.43$ $[-1.97,-0.92]$ & 26/27 & 57.6\,/\,3.1\% \\
\carla pooled                  & 290 & $-1.33$ $[-1.65,-1.02]$ & 51/55 & 50.7\,/\,2.4\% \\
\midrule
\nuplan test 1                 & 118 & $-0.77$ $[-0.97,-0.60]$ & 50/54 & 16.2\,/\,$-1.8$\% \\
\nuplan test 2                 &  96 & $-0.68$ $[-0.93,-0.47]$ & 33/40 & 17.0\,/\,$-1.1$\% \\
\nuplan pooled                 & 214 & $-0.73$ $[-0.89,-0.60]$ & 83/94 & 16.5\,/\,$-1.5$\% \\
\bottomrule
\end{tabular}
\end{table*}

\section{Plans never seen in training}
\label{sup:plangen}
From each admitted state of test set 2, plan $A$ was executed twice as in the original group and each new plan $B$ twice, with the original seeds, spawn order, warm-up, planner, tracker, deceleration limit (2\,m/s$^2$), gates, and labels.
Of 136 combinations, 115 were admitted, 16 failed the repeat, tracking, or feasibility gates, one failed the collision gate, and four were skipped for lack of a left lane in the same direction.
All models are evaluated unchanged.
\Cref{tab:plangen} reports each variant, where ``pred./real'' is the mean predicted change over the mean realized change of responsive agents.
Over all six plans, \method ranks responsive agents with an AUROC of 0.91 (\method w/o paired 0.53, IDM 0.70), and its top-mode skill is 26.5\% (IDM 31.3\%) with an LFC of 0.21\,m (IDM 0.05\,m).
Scoring $P$ candidate plans for a scene with four targets on one RTX 4090 takes 88, 102, 127, and 204\,ms for $P{=}1$, 8, 16, and 32 with the encoder output reused (105, 134, 184, and 312\,ms without), at a peak memory of 6.9\,GB for $P{=}32$.

\begin{table}[h]
\centering
\caption{Plans never seen in training, on test set 2 states (responsive-agent RE in m and skill; three seeds). $n$ is the number of responsive agents; the left lane change has too few responsive agents for a reliable estimate.}
\label{tab:plangen}
\setlength{\tabcolsep}{2.2pt}\footnotesize
\resizebox{\columnwidth}{!}{\begin{tabular}{l c cc cc cc c}
\toprule
& & \multicolumn{2}{c}{w/o paired} & \multicolumn{2}{c}{IDM} & \multicolumn{2}{c}{\method} & pred./real \\
\cmidrule(lr){3-4}\cmidrule(lr){5-6}\cmidrule(lr){7-8}
Plan $B$ & $n$ & RE & skill & RE & skill & RE & skill & \method \\
\midrule
Following $-$2\,m/s      & 71 & 2.08 & 2.2\%  & 1.50 & 29.3\% & 1.44 & 32.5\% & 0.49 \\
Following $-$6\,m/s      & 63 & 3.59 & 2.8\%  & 2.30 & 37.7\% & 1.66 & 54.9\% & 0.95 \\
Intersection $-$1\,m/s   & 54 & 1.00 & 0.3\%  & 0.88 & 11.9\% & 0.61 & 39.1\% & 0.75 \\
Intersection $-$3\,m/s   & 53 & 2.14 & $-$1.4\% & 1.59 & 24.5\% & 1.33 & 37.1\% & 1.04 \\
Lane change, left        & 4  & 4.00 & 4.1\%  & 3.09 & 26.0\% & 2.64 & 36.8\% & 0.67 \\
Lane change, right, 1\,s later & 14 & 4.52 & 1.0\%  & 2.62 & 42.7\% & 2.54 & 44.4\% & 0.99 \\
\midrule
All                      & 259 & 2.39 & 1.5\% & 1.67 & 31.3\% & 1.37 & 43.5\% & -- \\
\bottomrule
\end{tabular}}
\end{table}

\section{Additional results}
\label{sup:results}

\begin{figure*}[t]
\centering
\includegraphics[width=\textwidth]{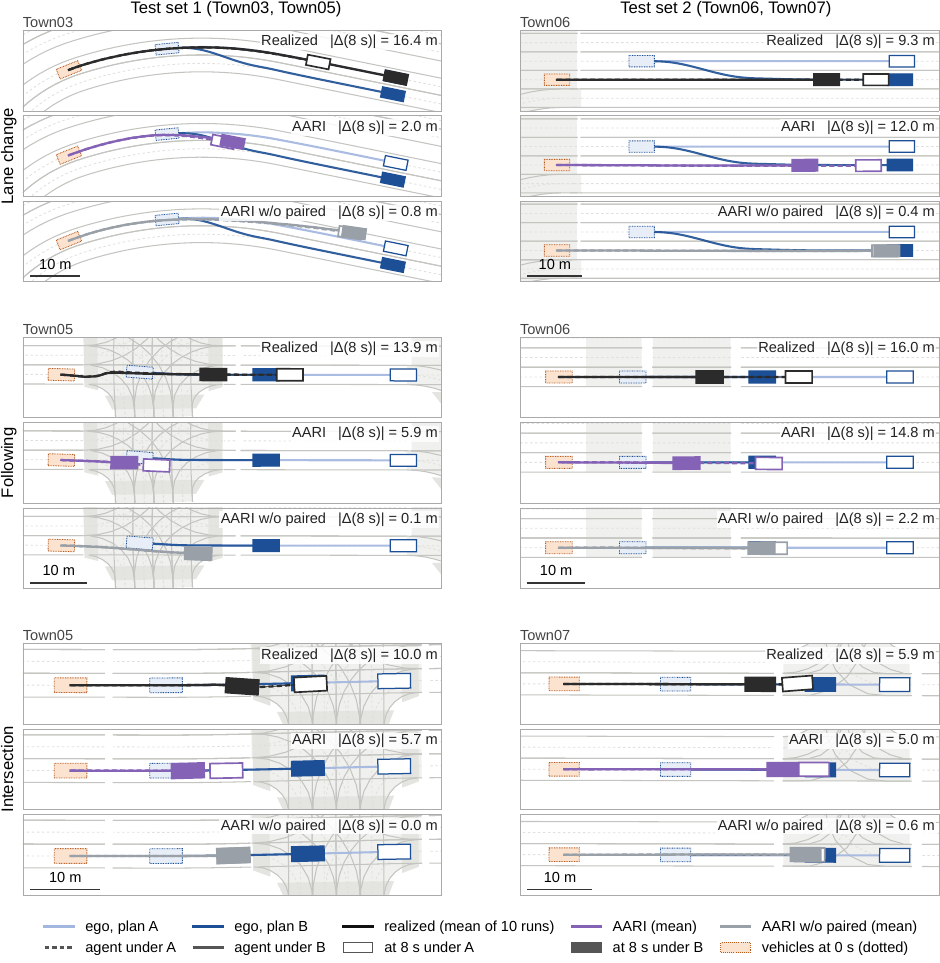}
\caption{\textbf{Responses in six test groups}, one per test set and interaction type, each among the three groups closest to the median skill of \method for its test set and type. Each scene is drawn in the frame of the responding agent. Boxes mark its position at 8\,s under plan $A$ (outline) and plan $B$ (filled), and the label gives their distance; thin black lines are the ten executions under each plan, thick black lines their mean, and predictions are the probability-weighted means of the 64 candidates.}
\label{fig:supp_qual}
\end{figure*}

\paragraph{Qualitative results.}
In the six groups of \cref{fig:supp_qual}, the realized futures under the two plans end 5.9--16.4\,m apart.
\method moves the responding agent in the direction of the realized response in every group, by 2.0--14.8\,m, whereas the predictions of \method w/o paired under the two plans end at most 2.2\,m apart.

\begin{table}[h]
\centering
\caption{Skill on test set 2 for each seed and, as three-seed means, for each interaction type. The IDM rule is deterministic.}
\label{tab:perseed}
\setlength{\tabcolsep}{2.5pt}\footnotesize
\begin{tabular}{l ccc ccc}
\toprule
& \multicolumn{3}{c}{seed} & \multicolumn{3}{c}{type} \\
\cmidrule(lr){2-4}\cmidrule(lr){5-7}
Model & 1 & 2 & 3 & Lane ch. & Follow. & Inters. \\
\midrule
IDM, fixed          & \multicolumn{3}{c}{32.1} & 46.1 & 33.5 & 16.1 \\
Pooled-mean w/o paired & 7.3 & 6.9 & 8.1 & 0.5 & 9.3 & 8.7 \\
\method-mean w/o paired & 3.2 & $-$0.1 & 6.9 & $-$2.7 & 5.5 & 2.8 \\
\,+ mean loss        & 5.4 & 0.3 & 5.1 & 1.5 & 4.9 & 2.0 \\
\,+ mean loss, one plan & 10.3 & 2.1 & 5.4 & 2.8 & 8.0 & 3.2 \\
\method w/o paired  & 7.4 & 0.6 & 1.4 & 1.3 & 5.0 & $-$0.4 \\
Pooled-mean         & 51.1 & 48.5 & 45.7 & 20.5 & 60.9 & 40.0 \\
\method-mean        & 55.0 & 53.5 & 51.5 & 44.7 & 62.2 & 37.4 \\
\method             & 60.6 & 55.9 & 56.4 & 57.2 & 64.8 & 38.7 \\
\bottomrule
\end{tabular}
\end{table}

\paragraph{Test set 2.}
Every paired model exceeds every factual model in every seed (\cref{tab:perseed}).
\method leads IDM with fixed parameters on every interaction type, by 11 points on lane change, 31 on following, and 23 on intersections.

\begin{table}[h]
\centering
\caption{Skill on test set 1 by interaction type (three-seed mean).}
\label{tab:type}
\setlength{\tabcolsep}{4pt}\small
\resizebox{\columnwidth}{!}{\begin{tabular}{l ccc}
\toprule
Model & Lane change & Following & Intersection \\
\midrule
IDM, fixed & 14.9\% & 24.6\% & 9.3\% \\
Pooled-mean w/o paired & 0.3\% & 9.5\% & 11.4\% \\
\method-mean w/o paired & $-$0.9\% & 4.6\% & 6.9\% \\
Pooled-mean & 13.0\% & 54.5\% & 47.2\% \\
\method-mean      & 20.9\% & 53.0\% & 47.9\% \\
\method          & 26.8\% & 50.4\% & 56.8\% \\
\bottomrule
\end{tabular}}
\end{table}

\begin{table}[h]
\centering
\caption{Ablations of \method-mean on validation (one seed). The \method-mean run used for all models has an RE of 1.587\,m.}
\label{tab:ablation_val}
\setlength{\tabcolsep}{3pt}\small
\resizebox{\columnwidth}{!}{\begin{tabular}{l ccc}
\toprule
Variant & RE & LFC & AUROC \\
\midrule
w/o null slot               & 1.727 & 0.160 & 0.844 \\
w/o agent propagation       & 1.620 & 0.150 & 0.861 \\
w/o $\mathcal L_{\mathrm{low}}$   & 1.392 & 0.210 & 0.879 \\
w/o $\mathcal L_{\mathrm{prior}}$ & 1.705 & 0.152 & 0.848 \\
\method-mean, 6000 updates          & 1.376 & 0.085 & 0.878 \\
\method-mean w/o paired, 6000 updates & 2.860 & 0.275 & 0.664 \\
\bottomrule
\end{tabular}}
\end{table}

\paragraph{Ablations and single trajectories.}
With the distribution-level objective, the null slot helps (\cref{tab:ablation_val}).
With the candidate-level loss, the action--agent null slot is not needed, and removing it improves every metric in Table~3.
The most likely mode of \method recovers 40.2\% of the response on test set 2 and 17.8\% on test set 1, against 32.8\% and 20.9\% for IDM, whose single trajectory changes low-response agents less (LFC 0.070 vs.\ 0.100\,m).
Per town on test set 2, \method recovers 65.7\% in Town06 and 24.1\% in Town07.
Doubling the budget improves \method-mean and leaves \method-mean w/o paired plan-blind (AUROC 0.664).

\begin{table}[h]
\centering
\caption{Ablation of \method with three seeds per variant (means). Each row below \method removes one component from it, without the null slot used in Table~3.}
\label{tab:ablation_seeds}
\setlength{\tabcolsep}{1.6pt}\footnotesize
\resizebox{\columnwidth}{!}{\begin{tabular}{l c cccc c}
\toprule
& Test set 1 & \multicolumn{4}{c}{Test set 2} & \nuplan \\
\cmidrule(lr){2-2}\cmidrule(lr){3-6}\cmidrule(lr){7-7}
Variant & Skill & Skill & Top & AUROC & LFC & minADE$_6$ \\
\midrule
\method & 43.2 & 57.6 & 40.2 & 0.950 & 0.100 & 0.787 \\
\midrule
w/o $\mathcal L_{\mathrm{anc}}$ & 38.5 & 52.2 & $-$1.2 & 0.935 & 0.126 & 0.788 \\
w/o $\mathcal L_{\mathrm{resp}}$ & 30.1 & 40.8 & 35.4 & 0.942 & 0.093 & 0.788 \\
w/o agent--agent & 43.4 & 52.8 & 36.0 & 0.946 & 0.127 & 0.812 \\
w/o $\mathcal L_{\mathrm{low}}$ & 48.0 & 58.8 & 45.4 & 0.946 & 0.254 & 0.786 \\
\bottomrule
\end{tabular}}
\end{table}

\paragraph{Ablations with three seeds.}
\Cref{tab:ablation_seeds} repeats the ablation of Table~3 on \method itself, with three seeds per variant.
Without $\mathcal L_{\mathrm{anc}}$ the most likely mode no longer responds (top-mode skill $-1.2\%$), and without $\mathcal L_{\mathrm{resp}}$ the skill falls by 17 points on test set 2 and 13 on test set 1.
Agent--agent attention adds 5 points of skill on test set 2, leaves test set 1 unchanged, and keeps the \nuplan minADE$_6$ at 0.787 instead of 0.812\,m.
Removing $\mathcal L_{\mathrm{low}}$ raises skill by 1--5 points but lets low-response agents move 0.25\,m instead of 0.10\,m.

\paragraph{Gradients of the factual loss.}
For each training group we compute the gradients $g_A$ and $g_B$ of $\mathcal L_{\mathrm{fact}}$ on the two branches with respect to the trainable pathway, split them into the shared part $c=(g_A+g_B)/2$ and the difference $d=(g_A-g_B)/2$, and compare $d$ with the gradient of $\mathcal L_{\mathrm{resp}}$ (\cref{tab:grad}).
At the Relational checkpoint, where both the paired models and their controls start, the two branch gradients are nearly parallel, and the difference carries 3\% of the energy.
After training it carries 14--17\%, and in all cases it is nearly orthogonal to the gradient of $\mathcal L_{\mathrm{resp}}$.
For reference, the factual gradients of two different training states have a median cosine of 0.21, so the two branches of a group share far more of their gradient than two states do.
The control without the null slot and \method itself show the same pattern in \cref{tab:grad}.

\begin{table}[h]
\centering
\caption{Factual gradients on the 393 training groups, as medians over groups and, for trained models, means over three seeds. The last row compares the branches of each group with those of a randomly chosen other group (393 pairs). The energy of $d$ is the share of $\|d\|^2$ in $\|c\|^2+\|d\|^2$, summed over groups.}
\label{tab:grad}
\setlength{\tabcolsep}{3pt}\footnotesize
\resizebox{\columnwidth}{!}{\begin{tabular}{l cccc}
\toprule
Checkpoint & $\|d\|/\|c\|$ & $\cos(g_A,g_B)$ & energy of $d$ & $\cos(g_{\mathrm{resp}},d)$ \\
\midrule
Relational (initialization) & 0.23 & 0.91 & 3.3\% & 0.00 \\
\method w/o paired, null slot & 0.43 & 0.72 & 15.4\% & $-0.04$ \\
\,+ mean loss & 0.41 & 0.74 & 14.1\% & $-0.01$ \\
\method w/o paired & 0.46 & 0.69 & 13.8\% & $-0.08$ \\
\method & 0.51 & 0.67 & 16.7\% & $-0.08$ \\
\midrule
Two different states, Relational & -- & 0.21 & -- & -- \\
\bottomrule
\end{tabular}}
\end{table}

\paragraph{Training-set fit and an unfrozen decoder.}
\Cref{tab:trainfit} evaluates the same checkpoints on their 393 training groups.
The factual controls fit little of the response there either, so their failure on held-out towns is not a generalization gap.
Unfreezing all six \mtr decoder layers and the prediction head of the control with the null slot, with the encoder frozen and otherwise the same recipe, recovers 1.7\% on test set 2 at the learning rate of the other models, $10^{-4}$ (AUROC 0.829, LFC 0.02\,m).
At $10^{-5}$ it recovers 13.9\% (responsive RE 2.257\,m, AUROC 0.850, LFC 0.075\,m, \nuplan minADE$_6$ 0.812\,m).

\begin{table}[h]
\centering
\caption{Skill of each model on the training, validation, and test set 2 groups (three-seed means).}
\label{tab:trainfit}
\footnotesize
\begin{tabular}{lccc}
\toprule
Model & train & val & test 2 \\
\midrule
\method & 59.1\% & 55.7\% & 57.6\% \\
\method w/o paired & 3.2\% & 1.9\% & 3.1\% \\
\method w/o paired, null slot & 4.1\% & 3.6\% & 4.9\% \\
\,+ unfrozen decoder, $10^{-5}$ & 9.4\% & 8.0\% & 13.9\% \\
\method-mean & 48.0\% & 45.5\% & 53.4\% \\
\method-mean w/o paired & 1.9\% & 1.9\% & 3.3\% \\
\bottomrule
\end{tabular}
\end{table}

\begin{table}[h]
\centering
\caption{\textbf{Response magnitude by controller} (test set 1 scenes, responsive agents): mean actual and \method-predicted change (m) and \method's skill (three seeds). AUROC over all agents: 0.875 default, 0.797 aggressive, 0.878 conservative.}
\label{tab:magnitude}
\setlength{\tabcolsep}{3.5pt}\small
\begin{tabular}{l ccc ccc}
\toprule
& \multicolumn{3}{c}{Following} & \multicolumn{3}{c}{Intersection} \\
\cmidrule(lr){2-4}\cmidrule(lr){5-7}
Controller & actual & pred. & skill & actual & pred. & skill \\
\midrule
Default      & 2.97 & 2.66 & 50.4\% & 1.83 & 1.69 & 56.8\% \\
Aggressive   & 3.67 & 2.07 & 37.3\% & 1.52 & 1.52 & 42.1\% \\
Conservative & 1.15 & 3.12 & $-$117.0\% & 1.70 & 1.94 & 21.1\% \\
\bottomrule
\end{tabular}
\end{table}

\paragraph{Response magnitude by controller.}
Over all interaction types, the skill of \method is 23.2\% under the aggressive controller (IDM 18.1\%) and $-34.6\%$ under the conservative one. Under the conservative controller, \method is worse than predicting no change, because \method predicts 3.12\,m for a following agent whose actual change is 1.15\,m.
Lane change under the conservative controller has only six responsive agents (actual change 1.51\,m; \method predicts 2.05\,m), and under the aggressive controller the responding agent changes by 4.50\,m and \method predicts 1.16\,m.
The controller is switched at $t{=}0$, after the shared warm-up and history, so the predictor's inputs are identical across controllers.

\end{document}